%% file: main.tex
\documentclass{article}
\usepackage{diagrare_preprint,times}
\usepackage{amsmath,amssymb,amsfonts}
\usepackage{booktabs}
\usepackage{graphicx}
\usepackage{microtype}
\usepackage[table]{xcolor}
\usepackage{url}
\usepackage{hyperref}
\usepackage{multirow}
\usepackage{array}
\usepackage{tabularx}
\usepackage{longtable}
\usepackage{needspace}
\usepackage{enumitem}
\usepackage{xspace}
\usepackage{subcaption}
\usepackage{fontawesome5}
\newcommand{\hficon}{\raisebox{-0.18ex}{\includegraphics[height=1.65ex]{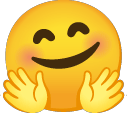}}}

\graphicspath{{figures/}}
\hypersetup{colorlinks=true,citecolor=blue!55!black,linkcolor=blue!55!black,urlcolor=blue!55!black}
\setlist{nosep,leftmargin=*}

\definecolor{linkblue}{HTML}{2C6CB0}
\definecolor{linkteal}{HTML}{0E7C6B}
\definecolor{linkgold}{HTML}{C68B16}
\definecolor{linkwine}{HTML}{8A1538}

\newcommand{\gp}{\gamma_{\mathrm{prior}}}
\newcommand{\gev}{\gamma_{\mathrm{evidence}}}
\newcommand{\DeltaE}{\Delta_{E}}
\newcommand{\DeltaP}{\Delta_{P}}
\newcommand{\bench}{\textsc{DiagRare-Bench}\xspace}
\newcommand{\RR}{\mathbb{R}}

\newcommand{\codeurl}{https://github.com/rdharini2001/DiagRare}
\newcommand{\dataurl}{https://huggingface.co/datasets/Dharini24/DiagRare_Bench}
\newcommand{\leaderboardurl}{https://huggingface.co/spaces/Dharini24/DiagRare-Leaderboard}

\title{\textsc{DiagRare-Bench}: Separating Disease Priors from Patient Evidence in Language Models for Clinical Diagnosis}

\author{%
\makebox[\textwidth][c]{%
\begin{tabular}{@{}c@{\hspace{2.5em}}c@{}}
\textbf{Dharini Raghavan} & \textbf{Amritpal Singh}\\
\normalfont Georgia Institute of Technology &
\normalfont Emory University
\end{tabular}%
}}

\iclrfinalcopy

\hypersetup{
    pdftitle={DiagRare-Bench: Separating Disease Priors from Patient Evidence in Language Models for Clinical Diagnosis},
    pdfauthor={Dharini Raghavan and Amritpal Singh}
}

\begin{document}
\maketitle
\begin{center}
\small \href{\codeurl}{\textcolor{black}{\faGithub}\enspace Code}\qquad
\href{\dataurl}{\hficon\enspace Dataset}\qquad
\href{\leaderboardurl}{\hficon\enspace Leaderboard}
\end{center}

\begin{abstract}
A differential diagnosis depends on both the findings of an individual patient and the prevalence of competing diseases. We introduce DiagRare-Bench to quantify how large language models (LLMs) weigh these two sources of information. We fit a Plackett--Luce model to ranked diagnoses, with disease prevalence and case-specific evidence as covariates. Its evidence coefficient, $\gev$, measures the change in fitted pairwise log odds per unit evidence contrast at a fixed prevalence contrast. The estimator requires only generated rankings, enabling black-box evaluation.

We evaluate 25 open-weight LLMs on 984 cases spanning 82 diseases and nine organ systems. Evidence responsiveness estimated from static rankings correlates with responses to independently varied evidence strength ($r=0.689$) and diagnostic recovery after new findings arrive ($r=0.860$). The coefficient also correlates with top-1 accuracy ($r=0.843$). Across 3,562 CUPCase reports and 22,901 RareArena cases, evidence coefficients correlate with those from the primary benchmark ($r=0.662$ and $r=0.790$, respectively). Changing the referral context shifts 7--50\% of top-ranked diagnoses across six LLMs, while aggregate accuracy changes by less than 3.3 percentage points per model. These findings show how ranked differentials and controlled interventions can complement diagnostic accuracy in evaluating LLM behavior. Code, data, and an expanded leaderboard of 32 LLMs are publicly available at https://github.com/rdharini2001/DiagRare
\end{abstract}

\section{Introduction}

A patient with a characteristic combination of clinical findings may have an uncommon disease even when a more prevalent condition produces similar symptoms. The differential diagnosis must reflect both the evidence for each condition and its prior probability. For large language models (LLMs) used in diagnostic reasoning, an important question is how strongly a change in patient evidence alters the ranking of competing diseases.

Clinical LLM evaluation increasingly draws on published case reports \citep{perets2025cupcase,chen2026rarearena}, electronic health records (EHRs) \citep{ma2024clibench,jiang2025medagentbench}, and longitudinal diagnostic tasks \citep{chen2026clindiag,feng2026diagbench}. Accuracy measures whether a model selects the reference diagnosis, while a ranked differential also describes its preferences among alternatives. We investigate whether those preferences can quantify evidence responsiveness and whether that measurement is associated with diagnostic revision when new findings become available.

We introduce \bench, a benchmark for black-box measurement of evidence responsiveness. For each LLM, we fit a Plackett--Luce model to its ranked differential diagnoses using disease prevalence and case-specific evidence as covariates. The fitted evidence coefficient, $\gev$, has a pairwise interpretation: it is the change in fitted log odds per unit difference in evidence, holding the prevalence contrast fixed. The estimator operates on generated rankings and requires neither logits nor hidden states.

We test the coefficient against diagnostic decisions under controlled changes in evidence. We estimate $\gev$ on 984 cases and test its association with behavior in two separate settings. In a factorial experiment, we vary evidence strength and stated prevalence independently. In a sequential experiment, we measure how often an LLM revises an initial competing diagnosis when target-specific findings arrive. Baseline evidence responsiveness correlates with both outcomes ($r=0.689$ and $r=0.860$, respectively). We also evaluate transfer to two independently constructed case-report benchmarks, CUPCase and RareArena, using a different evidence representation.

The coefficient summarizes diagnostic preferences under a shared evaluation protocol; targeted interventions characterize their dependence on clinical context. For example, changing the referral setting shifts up to half of top-ranked diagnoses while leaving aggregate accuracy nearly unchanged. We examine this phenomenon alongside medical knowledge, parameter-efficient fine-tuning, self-consistency, and test-time reasoning.

Our contributions are:
\begin{itemize}
    \item \textbf{Measuring evidence responsiveness from rankings.} A model-agnostic estimator quantifies the association of each feature with pairwise diagnostic preferences while controlling for the other.
    \item \textbf{Controlled diagnostic evaluation.} A benchmark of 984 cases across 82 diseases and nine organ systems, with factorial evidence interventions and sequential diagnostic revision tasks.
    \item \textbf{Independent behavioral validation.} Evaluation of the static ranking coefficient against evidence interventions, diagnostic recovery, and two external case-report datasets.
    \item \textbf{Analysis of diagnostic preferences.} Controlled comparisons of referral context, in-context medical knowledge, fine-tuning, and test-time inference reveal changes in diagnostic rankings alongside aggregate accuracy.
\end{itemize}

\section{Related Work}

\paragraph{Clinical LLM evaluation.}
Case-level evaluation extends clinical LLM assessment beyond examination-style questions. CliBench and MedAgentBench evaluate decisions involving structured clinical records and EHR actions \citep{ma2024clibench,jiang2025medagentbench}. CUPCase and RareArena examine uncommon and rare diagnoses using published case reports \citep{perets2025cupcase,chen2026rarearena}. MedCaseReasoning and DiagnosisArena evaluate diagnostic reasoning \citep{wu2025medcasereasoning,zhu2026diagnosisarena}, while MedFuzz uses adversarial perturbations to probe the robustness of medical question answering \citep{ness2025medfuzz}. Beyond medicine, RM-Bench uses controlled changes in content and style to evaluate reward model sensitivity \citep{liu2025rmbench}. Research on hidden stratification and model reliance motivates studying differences in model behavior that aggregate performance may obscure \citep{oakdenrayner2020hidden,fisher2019reliance}. ClinDiag evaluates iterative information acquisition and diagnostic procedures \citep{chen2026clindiag}, while DiagBench evaluates changes in diagnoses during inpatient admissions \citep{feng2026diagbench}. Our focus is the association between patient evidence and ranked diagnostic preferences, and how a coefficient estimated from static rankings relates to independently measured diagnostic revision.

\paragraph{Clinical prediction and evidence representation.}
Clinical prediction models derive disease-specific information from physiological signals, as in preterm birth prediction from electrohysterography \citep{raghavan2023ehg}, and from complementary imaging modalities, as in MRI--PET fusion for Alzheimer's disease classification \citep{suma2022mripet}. Evidence can also span organ systems: retinal microvascular measurements have been associated with coronary microvascular dysfunction \citep{raghavan2026octacmd}. Clinical LLMs face the broader task of integrating heterogeneous findings within a differential diagnosis. We study how those findings affect relative preferences among competing diseases.

\paragraph{Knowledge representations and model behavior.}
Representation studies examine what semantic information language models encode and how concepts are organized in hidden states \citep{park2025geometry}. In clinical imaging, physiology-guided radiomics has used intermediate imaging concepts and ordinal structure to make diagnostic predictions clinically interpretable \citep{raghavan2026phora}. Lightweight attention-based ensembles have also been developed for cardiac sound classification \citep{suma2024lightcardiac}. For LLMs, a related question is whether relevant medical knowledge is reflected in the final diagnostic ranking. Our approach estimates behavioral associations directly from generated rankings, independent of the architecture or representation space.

\paragraph{Discrete choice and ranking models.}
Luce, conditional-logit, and Plackett--Luce models provide established methods for relating choices to observable attributes of alternatives \citep{luce1959individual,mcfadden1974conditional,plackett1975analysis}. In phenotype-driven diagnosis, likelihood-ratio methods such as LIRICAL rank diseases using phenotype and genotype evidence \citep{robinson2020lirical}. We use a log-likelihood-ratio evidence score in a Plackett--Luce model to characterize the rankings produced by LLMs. The independent evidence interventions and sequential revision tasks test whether coefficients estimated from static rankings are associated with subsequent diagnostic behavior.

\section{Problem Formulation}
\label{sec:method}

\subsection{Diagnostic ranking as a choice model}

Let $x_i$ denote a diagnostic case and $\mathcal{D}_i$ its candidate diagnoses. A model $m$ and its decoding rule return a possibly partial ordering of $\mathcal{D}_i$. We describe this ordering using two candidate features:
\begin{equation}
    \phi_i(d)=\begin{bmatrix}p(d) & e_i(d)\end{bmatrix}^{\top},
\end{equation}
where $p(d)$ represents disease prior and $e_i(d)$ represents case-specific evidence. We approximate the ranking with the utility function
\begin{equation}
    U_{m,i}(d)=\theta_m^{\top}\phi_i(d)
    =\gp^{(m)}p(d)+\gev^{(m)}e_i(d).
    \label{eq:utility}
\end{equation}
The utility defines the fitted probability distribution over diagnostic rankings.

For a top-$k$ ranking $r_i=(d_{i1},\ldots,d_{ik})$, we use the Plackett--Luce likelihood
\begin{equation}
P_{\theta_m}(r_i)=\prod_{j=1}^{k}
\frac{\exp U_{m,i}(d_{ij})}
{\sum_{d\in\mathcal{D}_i\setminus\{d_{i1},\ldots,d_{i,j-1}\}}
\exp U_{m,i}(d)}.
\label{eq:pl}
\end{equation}
We estimate $\theta_m=(\gp^{(m)},\gev^{(m)})$ by regularized maximum likelihood:
\begin{equation}
\widehat{\theta}_m
=\arg\max_{\theta\in\RR^2}
\sum_i \log P_{\theta}(r_i)-\lambda\lVert\theta\rVert_2^2,
\qquad \lambda=10^{-3}.
\label{eq:mle}
\end{equation}
A common intercept cancels from the likelihood and is omitted from the mathematical specification.

\subsection{Evidence responsiveness}

For candidates $a$ and $b$, let $\Delta p_{ab}=p(a)-p(b)$ and $\Delta e_{i,ab}=e_i(a)-e_i(b)$. Under the fitted choice model, their pairwise log odds are
\begin{equation}
\log\frac{P(a\succ b\mid x_i)}{P(b\succ a\mid x_i)}
=\gp\Delta p_{ab}+\gev\Delta e_{i,ab}.
\label{eq:pairwise}
\end{equation}
Consequently,
\begin{equation}
\frac{\partial}{\partial\Delta e_{i,ab}}
\log\frac{P(a\succ b\mid x_i)}{P(b\succ a\mid x_i)}=\gev.
\label{eq:derivative}
\end{equation}
We call $\gev$ \emph{evidence responsiveness}: it quantifies how strongly the fitted diagnostic ranking varies with an evidence contrast after accounting for the prior contrast. We hold the evidence scale, prompt, candidate set, and decoding rule fixed within each experiment, so the coefficient is comparable across LLMs under a common protocol. Across datasets with different evidence representations, we assess correlations between model-level coefficients.

The pairwise formulation also provides a testable prediction. If an intervention increases the evidence contrast from $\Delta e$ to $\Delta e+\delta$ while holding $\Delta p$ fixed, the fitted model predicts
\begin{equation}
    \Delta\log\operatorname{odds}(a\succ b)=\gev\,\delta.
    \label{eq:finiteprediction}
\end{equation}
We test whether models with larger baseline $\gev$ show stronger responses to independently assigned evidence contrasts.

\section{DiagRare-Bench}
\label{sec:benchmark}

\subsection{Primary diagnostic cases}

We extend the earlier DiagRare constraint-satisfaction
benchmark of 696 vignettes and 58 diseases
\citep{raghavan2026deductive} to 984 controlled diagnostic
vignettes spanning 82 diseases and nine organ systems
(see Appendix~\ref{app:data}). Each disease contributes 12 cases across three difficulty levels. Cases specify both present and explicitly absent findings. At higher difficulty, the target shares more findings with a more prevalent disease in the same organ system, while retaining distinguishing evidence. Sampling targets across the prevalence range creates cases in which the evidence and prior favor different diagnoses. We use the ontology's rarity categories for stratified analyses.

For diagnosis $d$, we define the prior feature as $p(d)=\log P(d)$, where $P(d)$ is its recorded prevalence in the ontology. The evidence feature is a sum of log-likelihood-ratio contributions from observed and explicitly absent findings, using stipulated finding probabilities (Appendix~\ref{app:followup-provenance}). The ontology classifies findings as required, supporting, excluding, or unrelated. We fix the scoring parameters before model evaluation and examine alternative settings in a sensitivity analysis. A reference scorer based on the same generative assumptions achieves 98.1\% top-1 and 99.8\% top-3 accuracy, confirming that the scoring rule recovers the intended diagnosis in this controlled setting.

\subsection{External case reports}

We evaluate whether the ranking analysis transfers beyond the structured ontology using the 3,562 released CUPCase reports \citep{perets2025cupcase} and 22,901 RareArena cases \citep{chen2026rarearena}. Both datasets are independently constructed from published clinical case reports and require a different evidence representation. We define $p(d)=\log(1+\text{PubMed count})$ and compute $e_i(d)$ as the TF-IDF cosine similarity between the case text and a description of diagnosis $d$. The highest TF-IDF similarity identifies the correct candidate in 49.6\% of CUPCase cases and 35.5\% of RareArena cases, exceeding the 25\% chance rate for four candidates. Because the feature scales differ from the primary benchmark, we assess transfer through cross-model correlations rather than comparing absolute coefficient magnitudes.

\subsection{Randomized evidence and stated-prior experiment}
\label{sec:interventions}

To test whether the fitted coefficient tracks responses to controlled changes in evidence, we conduct a $3\times3$ factorial experiment involving 27 target--confounder disease pairs. We independently vary target-supportive evidence across weak, medium, and strong levels and stated prevalence across three conditions: the target is rarer than, equally common as, or more common than the confounder. Each model chooses between the two diagnoses.

Let $Y_{m,j}(e,p)\in\{0,1\}$ indicate whether model $m$ chooses the target for pair $j$ at evidence level $e$ and stated-prior condition $p$. For complete responses, we define the effect of stronger evidence as
\begin{equation}
\DeltaE^{(m)}=
\frac{1}{3J}\sum_{j=1}^{J}\sum_{p}
\left[Y_{m,j}(e_{\mathrm{strong}},p)-Y_{m,j}(e_{\mathrm{weak}},p)\right],
\qquad J=27.
\label{eq:deltae}
\end{equation}
In practice, we exclude unparsed responses, average available strong--weak contrasts within each disease pair, then average over pairs with at least one contrast (Appendix~\ref{app:causal}). The factorial design allows us to estimate the evidence effect at each stated prior and examine their interaction.

\subsection{Sequential diagnostic revision}

Clinical evidence often arrives after an initial diagnosis. To examine how models incorporate new findings, we construct 82 target--confounder pairs and present two evidence blocks in opposite orders. In the confounder-first condition, the initial block supports the competing diagnosis, followed by target-specific evidence. Let $Y_{m,j,t}^{C\rightarrow T}$ indicate target choice at step $t$. We define diagnostic recovery as
\begin{equation}
R_m=
\frac{\sum_j \mathbf{1}[Y_{m,j,1}^{C\rightarrow T}=0]Y_{m,j,2}^{C\rightarrow T}}
{\sum_j \mathbf{1}[Y_{m,j,1}^{C\rightarrow T}=0]}.
\label{eq:recovery}
\end{equation}
Recovery uses pairs with a parsed confounder choice at step 1 and a parsed choice at step 2. Both presentation orders contain identical evidence by the final step. We therefore measure order dependence as
\begin{equation}
O_m=\frac{1}{J}\sum_j
\left(Y_{m,j,2}^{C\rightarrow T}-Y_{m,j,2}^{T\rightarrow C}\right),
\label{eq:order}
\end{equation}
where $J$ is the number of pairs with parsed final responses in both orders, and positive $O_m$ indicates that the model chooses the target more often when its supporting evidence arrives second.

\section{Experimental Setup}

We evaluate 25 open-weight checkpoints spanning general-purpose and medically specialized models, allowing comparisons across model families and training regimes. Baseline coefficient estimates are available for 21 checkpoints (Appendix~\ref{app:models}). Twenty overlap with each external case-report evaluation, and 17 contribute at least five eligible observations to the sequential-recovery analysis. Seven additional checkpoints extend the baseline evaluation to 32 models; we analyze that expanded panel separately.

The primary task asks each model to produce a three-diagnosis differential from a fixed vocabulary of 82 diseases. The external tasks require ranking four supplied candidates. When a response begins with a valid ranking but later deviates from the requested format, we retain the longest valid prefix. We use Pearson correlation for cross-model associations and report Spearman correlation as a rank-based check; all tests are two-sided. We estimate intervention uncertainty by bootstrapping disease pairs. We report output coverage and repeat key comparisons using a minimum coverage threshold; the appendix gives the prompts, decoding settings, and uncertainty estimates.

\section{Results}
\label{sec:results}

\subsection{Static rankings correlate with responses to evidence interventions}

\begin{figure}[!htbp]
\centering
\includegraphics[width=\linewidth]{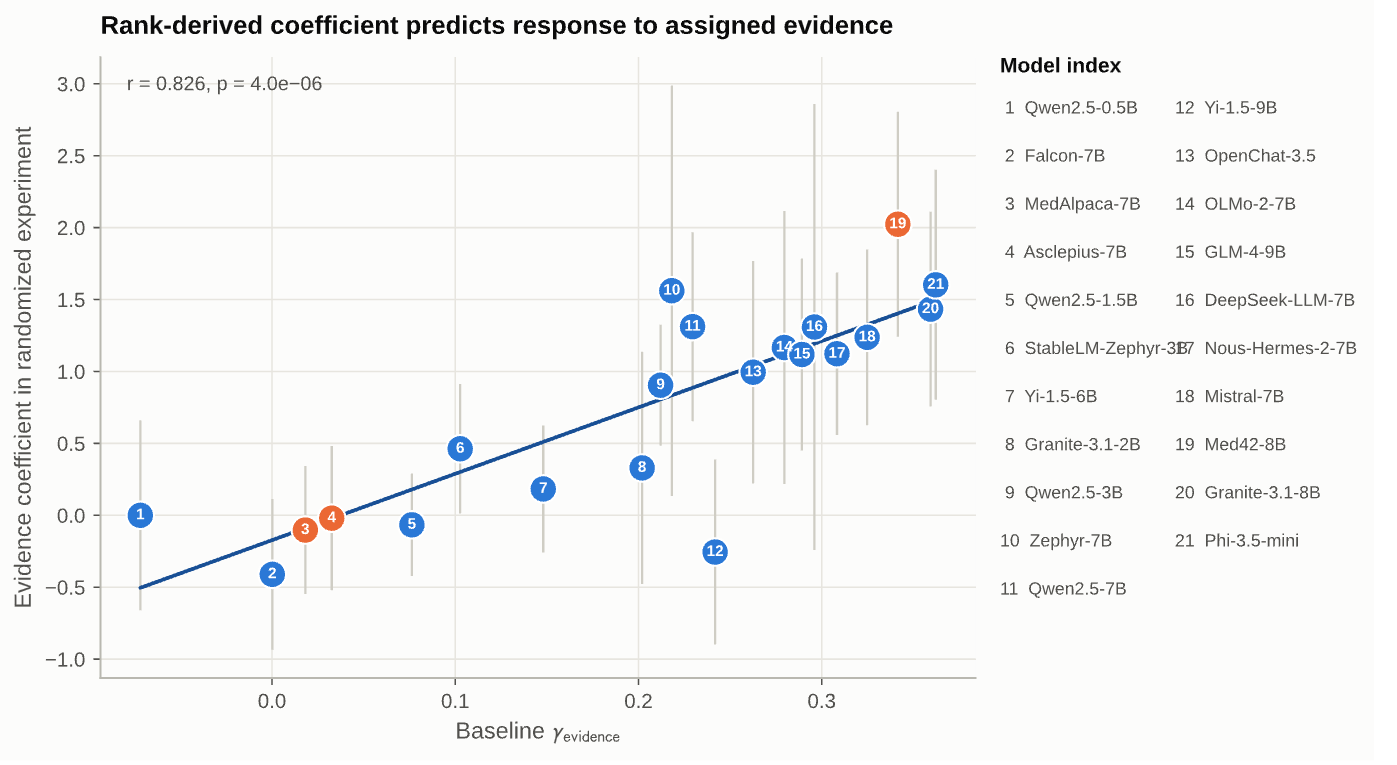}
\caption{Evidence responsiveness across independent evaluation protocols. The horizontal axis shows the baseline coefficient from ranked differentials; the vertical axis shows the ordinal evidence-response coefficient from the randomized evidence and stated-prior experiment.}
\label{fig:causal-validation}
\end{figure}

\begin{figure}[t]
\centering
\includegraphics[width=\linewidth]{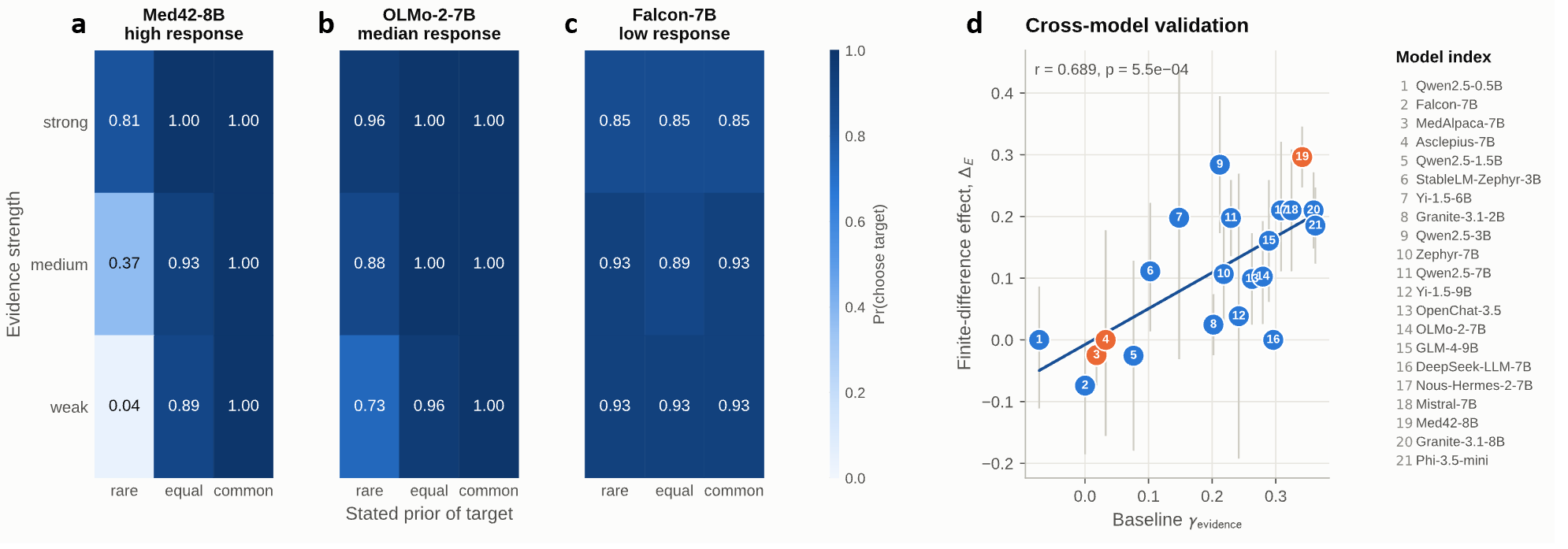}
\caption{Diagnostic choices under independently varied evidence strength and stated prevalence. The first three panels show target-choice probabilities for representative models; the final panel relates baseline $\gev$ to the experimental evidence effect $\DeltaE$.}
\label{fig:response-surface}
\end{figure}

Our first test of the static ranking coefficient is its association with choices in the randomized $3\times3$ experiment. Baseline $\gev$ correlates with the effect of strengthening target-supportive evidence, $\DeltaE$ (Pearson $r=0.689$, $p=5.5\times10^{-4}$; Spearman $\rho=0.668$, $p=9.3\times10^{-4}$). A logistic analysis using ordinal evidence levels yields a stronger association between the baseline coefficient and the experimental evidence-response coefficient ($r=0.826$, $p=4.0\times10^{-6}$; Figure~\ref{fig:causal-validation}). Figure~\ref{fig:response-surface} shows how target choice varies across the factorial conditions. The finite-difference association remains positive under leave-one-model-out analysis, with correlations ranging from $r=0.639$ to $r=0.759$.

For $\gp$, the correlations with responses to explicitly stated prevalence are $r=-0.006$ (ordinal, $p=0.979$) and $r=-0.143$ (finite difference, $p=0.535$; Appendix~\ref{app:causal}). We use $\gp$ to describe the association with baseline prevalence in the ranked differential.

\subsection{Evidence responsiveness correlates with diagnostic revision}

\begin{figure}[t]
\centering
\includegraphics[width=\linewidth]{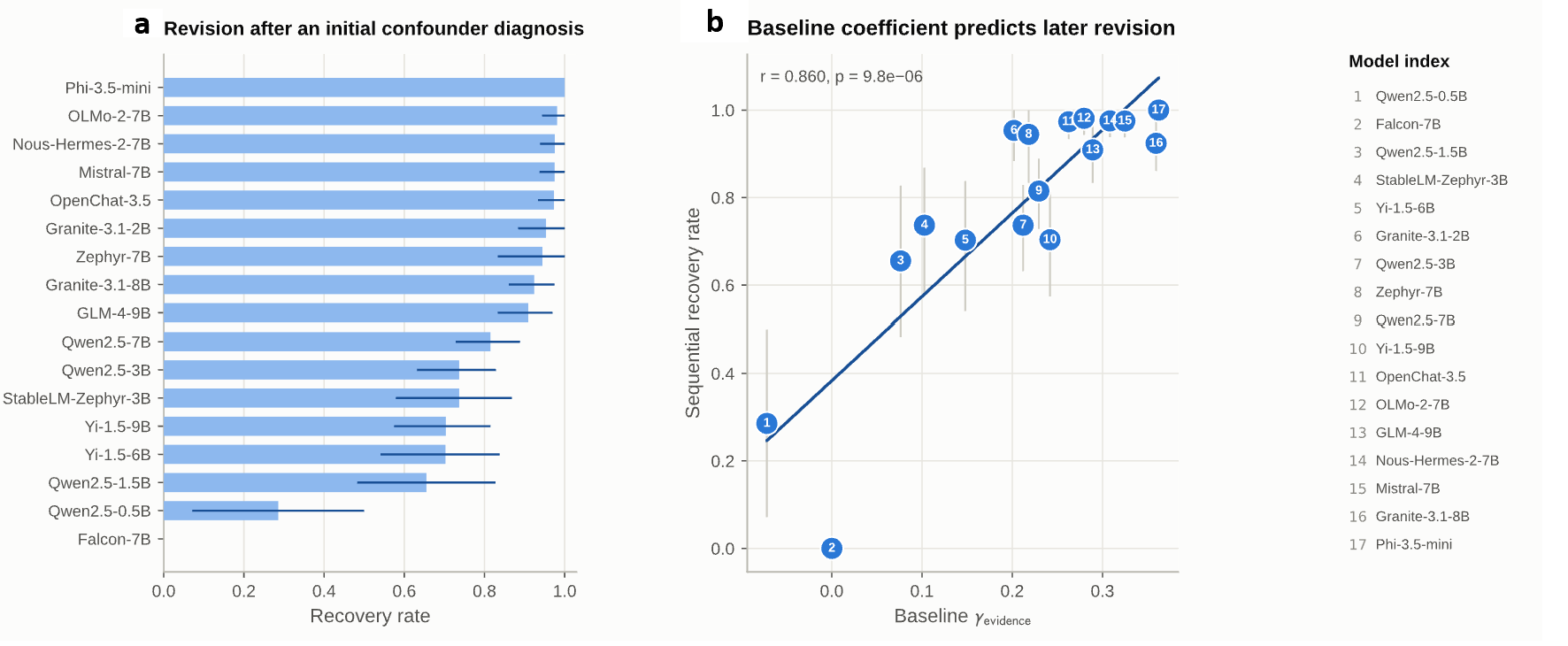}
\caption{Sequential diagnostic revision. Left: recovery after target-specific evidence is added to an initial confounder diagnosis. Right: recovery versus baseline $\gev$ across 17 models with at least five eligible cases.}
\label{fig:sequential}
\end{figure}

We next examine whether a coefficient derived from a single diagnostic response tracks diagnostic revision over multiple turns. Across the 17 models with sufficient eligible observations, baseline $\gev$ correlates strongly with recovery after target-specific evidence arrives (Pearson $r=0.860$, $p=9.8\times10^{-6}$; Spearman $\rho=0.811$, $p=7.9\times10^{-5}$; Figure~\ref{fig:sequential}). Recovery rates range from 0 to 1, and the association remains positive in every leave-one-model-out analysis.

We also test whether evidence order affects the final diagnosis. Both presentation orders contain identical findings at the final step, yet all 17 models choose the target more often when its supporting evidence appears second. This pattern is consistent with a recency effect: final diagnostic preferences depend on the order in which identical findings are presented.

\subsection{Evidence responsiveness is associated with diagnostic accuracy}

\begin{figure}[t]
\centering
\includegraphics[width=\linewidth]{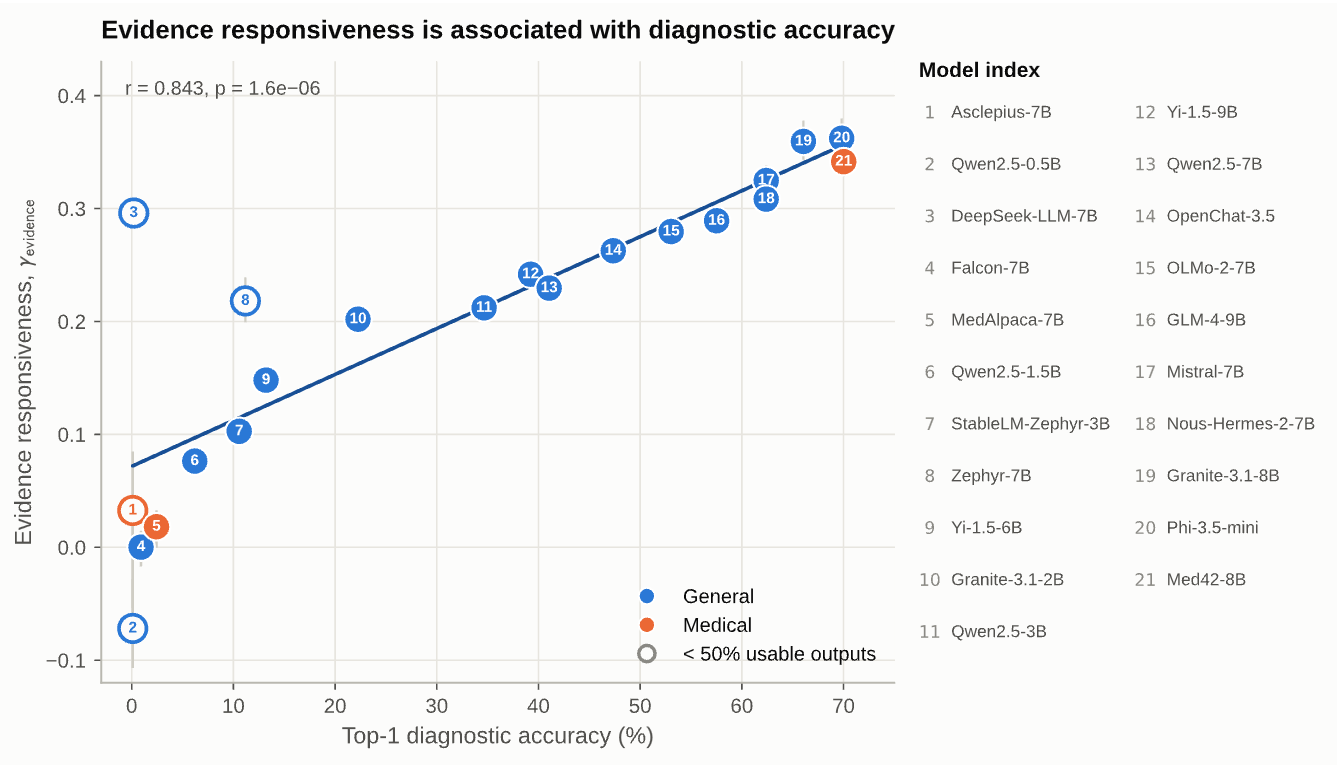}
\caption{Evidence responsiveness and top-1 diagnostic accuracy across open-weight models. The coefficient is estimated from ranked differentials over the same 984 cases.}
\label{fig:accuracy}
\end{figure}

Across the 21 models with coefficient estimates, $\gev$ is strongly associated with top-1 diagnostic accuracy (Pearson $r=0.843$, $p=1.6\times10^{-6}$; Spearman $\rho=0.860$, $p=5.7\times10^{-7}$; Figure~\ref{fig:accuracy}). The association strengthens to $r=0.974$ among the 17 models with at least 50\% usable outputs. In contrast, the prior coefficient shows little association with accuracy ($r=-0.120$, $p=0.61$). The evidence feature is designed to distinguish target from competing diagnoses, which helps explain the close association with accuracy. In leave-one-model-out prediction, adding $\gev$ to accuracy changes recovery RMSE from 0.219 to 0.167 ($n=17$; 95\% bootstrap interval for the improvement: $[-0.009,0.108]$) and evidence-effect RMSE from 0.075 to 0.079 ($n=21$). We report comparisons across 13 outcomes, including leave-one-family-out analyses, in Appendix~\ref{app:followup-value}.

\subsection{Evidence responsiveness across independent case-report datasets}

We examine whether differences in evidence responsiveness persist across clinical case distributions and evidence representations. The coefficient estimated on CUPCase correlates with the primary benchmark coefficient at $r=0.662$ ($p=0.0015$, $n=20$), while RareArena yields $r=0.790$ ($p=3.4\times10^{-5}$, $n=20$). The coefficients from CUPCase and RareArena also correlate strongly with each other ($r=0.925$, $p=1.1\times10^{-7}$, $n=17$ in the common panel).

The coefficients remain positively correlated across structured vignettes and case reports, despite the change from a likelihood-ratio-based score to lexical similarity.

\subsection{Fine-tuning and test-time inference}

We examine whether parameter-efficient fine-tuning and test-time inference affect evidence responsiveness and accuracy to the same extent. QLoRA adaptation \citep{dettmers2023qlora} of Qwen2.5-7B improves accuracy from 40.9\% to 63.1\%, while $\gev$ increases from 0.215 to 0.237 on the 696-case evaluation split. The improvements extend to 216 cases from organ systems excluded from adaptation, where accuracy rises from 43.1\% to 63.0\% and $\gev$ from 0.306 to 0.386.

Self-consistency, which aggregates sampled responses \citep{wang2023selfconsistency}, produces a different pattern. Five-sample aggregation improves Qwen2.5-3B accuracy from 34.7\% to 41.3\%, with $\gev$ changing from 0.212 to 0.222. For Qwen2.5-7B, accuracy rises from 41.1\% to 47.5\%, while $\gev$ changes from 0.230 to 0.244. The two measurements quantify distinct aspects of the improvement under sample aggregation.

We also examine test-time reasoning in Qwen3-8B under fixed generation budgets. Without thinking, the model achieves 74.4\% top-1 accuracy, $\DeltaE=0.309$, and sequential recovery of 0.975. The 512-token budget is exhausted on all 984 baseline ranking prompts, and the 2,048-token budget on 89.3\% of a 300-case sample. On the shorter intervention tasks, $\DeltaE$ is 0.309, 0.000, and 0.136 for no-thinking, 512-token, and 2,048-token conditions, respectively; recovery is 0.975, 0.983, and 0.962. These results show how allocating the generation budget to reasoning affects both output coverage and responses to controlled evidence changes. Related work on diffusion and flow models shows that sampling schedules and solvers can affect downstream image measurements \citep{raghavan2026generationpath}.

\subsection{Medical knowledge and clinical context shape diagnostic preferences}
\label{sec:additional-behavior}

We first examine whether models can apply disease--finding relationships independently of familiar disease names. Replacing disease names with arbitrary aliases reduces top-1 accuracy from 0.81 to 0.35. Supplying the corresponding disease profiles restores accuracy to 0.76, demonstrating that LLMs can apply disease--finding relationships supplied in context without recognizable disease names (Appendix~\ref{app:followup-knowledge}, Figure~\ref{fig:followup-knowledge}).

We then examine how referral context affects diagnostic rankings while holding patient findings and candidate diagnoses fixed. Across six models with high output coverage, rare-disease referral framing reduces the fitted prior coefficient in every model, with disease-clustered confidence intervals excluding zero. Across models, 7--50\% of top-ranked diagnoses change and 62--86\% of switches favor less prevalent alternatives, while overall accuracy changes by less than 3.3 percentage points per model, with confidence intervals that include zero (Appendix~\ref{app:followup-context}, Figure~\ref{fig:followup-context}).

The referral prompt includes the clinical assumption that common conditions have typically been excluded. For Qwen2.5-7B, 130 initially incorrect decisions become correct and 101 initially correct decisions become incorrect, yielding a net gain of 29 despite 231 changes in correctness.

\section{Robustness and Behavioral Controls}
\label{sec:robust}

We assess sensitivity to the response format, evidence feature, and ranking likelihood. With teacher-forced candidate scoring, which avoids free-text disease-name parsing, Qwen2.5-1.5B, Mistral-7B-Instruct, and Phi-3.5-mini retain positive, significant evidence coefficients. Shuffling the evidence feature within cases drives $\gev$ toward zero, while shuffling the prior has little effect. A Bradley--Terry estimator also preserves a similar model ordering.

Across 16 evidence-scoring parameterizations, the reference scorer ranks the same diagnosis first in 99.9\% of the 984 cases. Two independently regenerated benchmark variants yield Qwen2.5-7B coefficients of 0.226 and 0.228, close to 0.230 on the primary benchmark. Refitting existing rankings with restricted candidate sets changes coefficient magnitudes but largely preserves the ordering of the tested models. We further test candidate-set sensitivity by re-prompting models on 60 disease pairs across four conditions. Median target--confounder preference changes are 1.3--1.9 percentage points. Formal tests of independence of irrelevant alternatives (IIA) reject exact specification in 83\% of 255 comparisons (Appendix~\ref{app:followup-model}, Figure~\ref{fig:followup-model}).

We also examine sensitivity to clinically irrelevant text. Across eight models, larger evidence coefficients are associated with fewer top-1 changes after adding an irrelevant sentence ($r=-0.753$, $p=0.031$). Source verification and correction elicit distinct behaviors: five of 14 usable checkpoints distinguish verified from fabricated findings under our criterion, and models respond more consistently to explicit retractions (Appendix~\ref{app:followup-clinical}, Figure~\ref{fig:followup-behavior}).

\section{Discussion}

The main finding is that a coefficient derived from static diagnostic rankings tracks the response to stronger clinical evidence and diagnostic recovery across LLMs. Its pairwise log-odds interpretation (Equation~\ref{eq:pairwise}) makes comparisons possible across model families and training regimes under a shared protocol. The cross-benchmark correlations suggest that these differences in ranking behavior are also visible in independently constructed case-report datasets.

Accuracy and evidence responsiveness are closely related. In the expanded, coverage-filtered panel of 21 checkpoints up to 72B parameters, their Spearman correlation is $\rho=0.984$. Models that perform well on the structured task therefore also tend to assign greater relative preference to evidence-supported diagnoses. The ranking model provides an interpretable description of this behavior, and direct interventions characterize how it changes under different conditions.

Paired comparisons reveal why the entire differential matters. Mistral-7B-Instruct and Nous-Hermes-2-7B achieve the same top-1 accuracy but differ in prior coefficients and top-3 accuracy (Appendix~\ref{app:followup-matched}). Changing the referral context produces large shifts in individual diagnoses with small changes in aggregate accuracy. The sequential experiment further shows that identical final findings can produce different diagnoses depending on presentation order. Together, these findings motivate evaluation at the case and differential level, particularly for LLMs used in settings where evidence is acquired over time. The distinction between static performance and behavior under successive observations also arises in world-model evaluation, where offline rollout accuracy can rank estimators differently from closed-loop control performance \citep{raghavan2026rollouts}.

Clinical risk models illustrate the importance of accounting for patient characteristics: retinal imaging-based cardiovascular risk stratification in cancer patients has been evaluated with clinical covariate adjustment \citep{raghavan2026retonco}. For diagnostic LLMs, patient-specific context and the evidence for a particular disease can likewise be studied through separate interventions. The alias experiment isolates the use of supplied disease--finding relationships from disease-name recognition. The source-verification and retraction experiments further distinguish sensitivity to diagnostic content from sensitivity to its provenance. These findings motivate evaluating evidence responsiveness together with candidate generation, abstention, and information reliability in clinical LLMs.

\section{Limitations}

The structured benchmark enables controlled comparisons of diagnostic evidence and prevalence within a fixed candidate set. Its 82-disease ontology uses stipulated finding probabilities under a conditional-independence approximation; these are not empirical clinical likelihoods. The required, supporting, and excluding labels are operational categories, and some rarity labels differ from population-based definitions. Independent physician adjudication of the 888 disease--finding relationships and open-ended answer matches remains necessary. The external case-report evaluations broaden the case distribution but use TF-IDF similarity and PubMed counts as evidence and prior proxies, respectively. The Orphanet-derived evaluation uses the same phenotype frequencies for case construction and evidence scoring.

The fitted coefficients characterize observed ranking behavior under specified prompts, evidence scales, candidate sets, and decoding rules. They do not identify an LLM's internal reasoning process. Disease familiarity, patient-specific priors, and other omitted factors can influence the estimates; formal IIA tests indicate departures from the Plackett--Luce specification. Alternative estimators, richer choice models, and candidate-set interventions assess the sensitivity of the results to these assumptions. The prior coefficient does not reliably track responses to explicitly stated prevalence. The evidence coefficient's strong association with accuracy also limits the evidence for incremental predictive utility; we have not established a standalone model-selection criterion. A global coefficient cannot characterize all disease- or evidence-specific failure modes.

The factorial and sequential experiments cover 27 and 82 disease pairs, respectively, and their estimates condition on parsed responses. Sparse rankings produce uncertain coefficient estimates, which we examine through coverage-restricted analyses. The main protocol evaluates ranking within a supplied differential; the open-ended, abstention, source-reliability, EHR, and image experiments address distinct aspects of diagnosis and do not establish clinical safety or prospective clinical utility. The referral intervention changes the full clinical framing, including the implied exclusion of common conditions. The alias experiment measures use of provided relationships rather than independently assessing each model's existing medical knowledge. The Qwen3 reasoning-budget results are specific to the tested checkpoint and token budgets.

\section{Conclusion}

DiagRare-Bench provides a model-agnostic method for measuring how LLMs rank competing diagnoses in relation to patient findings and disease prevalence. Evidence responsiveness estimated from static rankings correlates with responses to independent evidence interventions and with diagnostic revision as new findings arrive. Paired evaluations also reveal substantial changes in diagnostic preferences at nearly constant accuracy. These findings establish ranked differentials as a useful source of behavioral measurements for clinical LLM evaluation, alongside accuracy and direct tests of evidence use.

\section*{Ethics Statement}
The primary synthetic benchmark is generated from disease profiles and does not contain patient records or personally identifiable information. CUPCase and RareArena are previously released case-report datasets, which we use under their original terms and with their original attribution. Our experiments are intended to study how language models use diagnostic evidence. The benchmark is intended for research use; clinical deployment would require separate evaluation of safety and reliability.

\section*{Data and Code Availability}
The benchmark data are available at \href{\dataurl}{Hugging Face}, and the analysis code and aggregate result tables are available on \href{\codeurl}{GitHub}. The \href{\leaderboardurl}{leaderboard} includes the original 25 checkpoints and seven additional baseline evaluations. Raw model predictions and some third-party inputs are obtained separately, as described in the repository.

\section*{AI Use Statement}
Language models were used for manuscript organization and language editing. The authors are responsible for the scientific content, numerical results, and interpretation.

\bibliography{references}
\bibliographystyle{unsrtnat}

\clearpage
\appendix
\input{supplementary}

\end{document}

%% file: supplementary.tex
\section{Supplementary Overview}
\label{app:overview}

Sections~\ref{app:data}--\ref{app:models} describe the data, choice model, evidence interventions, and model panel. Sections~\ref{app:robustness}--\ref{app:landscape} examine sensitivity to the evidence feature, choice likelihood, model scale, and inference procedure. Sections~\ref{app:prompts} and~\ref{app:repro} provide the evaluation prompts and data availability. Section~\ref{app:followup} reports additional experiments on clinical context, diagnostic revision, and ranking-model specification.

\section{Structured and External Evaluation Data}
\label{app:data}
\label{app:features}

\subsection{Primary diagnostic cases}

The primary evaluation comprises 984 synthetic cases spanning 82 diagnoses and nine organ systems. Each diagnosis has a profile of required and supporting findings, informative absences, and disease-frequency metadata. Cases are generated from these profiles rather than patient records. A fixed disease vocabulary and explicitly present or absent findings allow us to vary case evidence and disease prior separately.

For case $x$ and diagnosis $d$, the evidence score $e(d,x)$ measures agreement between observed findings and the disease profile. Required findings receive more weight than supporting findings; explicit contradictions reduce the score. We fix the scoring rule before comparing models and evaluate 16 alternative settings for required, supporting, and exclusionary findings. The highest-scoring diagnosis remains unchanged in 99.9\% of cases across this grid.

The prior feature is the log of the recorded disease prevalence. Replacing log prevalence with within-set prevalence rank or three rarity categories leaves the evidence coefficient nearly unchanged for representative models (Section~\ref{app:prevalence}).

\subsection{External case-report evaluations}

We analyze all 3,562 released CUPCase reports and 22,901 RareArena cases. Because these datasets lack the primary benchmark's disease--finding profiles, we construct features from the published case text and candidate descriptions. The evidence feature is TF-IDF cosine similarity between each case and candidate diagnosis description; the prior proxy is the log of one plus the PubMed article count for the diagnosis name. We truncate case text to 4,000 characters for both model inference and feature computation so that they use the same case prefix.

The lexical evidence feature assigns the highest score to the correct diagnosis in 49.6\% of CUPCase and 35.5\% of RareArena cases, above the 25\% chance level for four candidates. The case reports test whether model-level evidence responsiveness generalizes to a lexical evidence representation and independently constructed cases. Because feature definitions and scales differ, we compare cross-model correlations rather than raw coefficient magnitudes.

\section{Rank Model and Estimation}
\label{app:choice}
\label{app:estimators}

\subsection{Plackett-Luce likelihood}

For model $m$, case $x$, and diagnosis $d$, define
\begin{equation}
    \phi(d,x)=\begin{bmatrix}p(d) & e(d,x)\end{bmatrix}^{\top},
    \qquad
    U_m(d,x)=\theta_m^{\top}\phi(d,x),
\end{equation}
with $\theta_m=(\gp^{(m)},\gev^{(m)})^{\top}$. If the model returns the ordered list $d_1\succ d_2\succ\cdots\succ d_K$ from candidate set $\mathcal{D}$, the likelihood is
\begin{equation}
P(d_1,\ldots,d_K\mid x,\theta_m)=
\prod_{k=1}^{K}
\frac{\exp U_m(d_k,x)}
{\sum_{d\in\mathcal{D}\setminus\{d_1,\ldots,d_{k-1}\}}\exp U_m(d,x)}.
\end{equation}
We estimate $\theta_m$ separately for each checkpoint with an $L_2$ penalty of $10^{-3}\lVert\theta_m\rVert_2^2$. The implementation includes a common intercept that cancels from the likelihood; it does not affect the fitted choice probabilities. For candidates $a$ and $b$,
\begin{equation}
\log\frac{P(a\succ b\mid x)}{P(b\succ a\mid x)}
=\gp\big[p(a)-p(b)\big]+\gev\big[e(a,x)-e(b,x)\big].
\end{equation}
The evidence coefficient is therefore the slope of fitted pairwise log odds with respect to an evidence difference. This interpretation is conditional on the feature scale and candidate set.

The intervention and sequential tasks test the association between this fitted slope and diagnostic behavior measured separately.

\subsection{Identifiability and protocol dependence}

Identification of both coefficients requires variation in the two candidate features. Within each evaluation, we fix the prompt, candidate set, feature scale, and decoding rule. We assess sensitivity to sparse rankings through coverage-restricted analyses and compare model-level associations across datasets with different feature definitions.

The estimator uses ranked outputs without requiring normalized diagnosis probabilities or model logits. We also estimate evidence effects from teacher-forced candidate scores for three checkpoints to test whether the observed relationship depends on free-text parsing (Section~\ref{app:robustness}).

\subsection{Uncertainty}

The primary per-model intervals use a case-level bootstrap. For representative models, we additionally resample target diseases (keeping their cases together), compute organ-system-clustered intervals, and examine leave-one-disease-out estimates. For Qwen2.5-7B, the disease-clustered 95\% interval for $\gev$ is $[0.211,0.251]$, the organ-clustered interval is $[0.211,0.263]$, and the leave-one-disease-out range is $[0.228,0.234]$. For Phi-3.5-mini, these intervals are $[0.328,0.406]$ and $[0.324,0.414]$, with a leave-one-disease-out range of $[0.360,0.372]$.

\section{Randomized Evidence and Stated-Prior Experiment}
\label{app:causal}

We estimate baseline $\gev$ from diagnostic rankings, then test its relationship with independently assigned evidence strength and stated prevalence.

\subsection{Disease pairs and assignment}

We select 27 target--confounder pairs, with up to three from each of the nine organ systems. Each pair receives three evidence levels and three stated-prior conditions, giving $27\times3\times3=243$ prompts per model. To create a strong prior contrast, target and confounder rates are 1 and 10,000 per 100,000 in the target-rare condition, 1,000 and 1,000 when equal, and reversed in the target-common condition.

Evidence levels follow the target disease profile. Weak evidence contains one required target finding; medium evidence contains approximately half the required findings and one supporting finding; strong evidence contains all required findings and up to two supporting findings. Where applicable, strong evidence also excludes findings characteristic of the confounder. These experimental prompts are separate from the cases used to estimate baseline $\gev$.

\subsection{Finite-difference estimands}

Let $Y_{m,j}(e,p)$ denote target choice for model $m$, pair $j$, evidence level $e$, and stated-prior condition $p$. The model-level evidence effect is
\begin{equation}
\DeltaE^{(m)}=
\frac{1}{3J}\sum_{j=1}^{J}\sum_p
\left[Y_{m,j}(e_{\mathrm{strong}},p)-Y_{m,j}(e_{\mathrm{weak}},p)\right].
\end{equation}
The stated-prior effect is
\begin{equation}
\DeltaP^{(m)}=
\frac{1}{3J}\sum_{j=1}^{J}\sum_e
\left[Y_{m,j}(e,p_{\mathrm{target\ common}})-Y_{m,j}(e,p_{\mathrm{target\ rare}})\right].
\end{equation}
The expressions above describe the complete factorial design. For incomplete outputs, we exclude unparsed choices and average only contrasts for which both responses are available, first within each pair and then across pairs. We also compute the evidence-by-prior interaction and the strong--weak contrast under the target-rare condition. Confidence intervals resample eligible disease pairs.

Across 21 models with baseline estimates, $\gev$ correlates with $\DeltaE$ (Pearson $r=0.689$, $p=5.5\times10^{-4}$; Spearman $\rho=0.668$). The analogous association between $\gp$ and $\DeltaP$ is weak ($r=-0.143$, $p=0.535$). The two associations distinguish evidence responsiveness from the prevalence adjustment in the ranking model.

The factorial design measures the response to evidence at each stated prior, including cases where evidence and prevalence favor different diagnoses.

\section{Sequential Diagnostic Revision}
\label{app:sequential}

The factorial experiment measures choices from completed prompts. We also test whether models revise an earlier diagnosis when evidence arrives sequentially. Each of 82 target--confounder pairs is presented in both orders: confounder-supporting findings followed by target-specific findings, or the reverse. The final step contains the same combined evidence in both conditions.

Let $Y_{m,j,t}^{C\rightarrow T}$ and $Y_{m,j,t}^{T\rightarrow C}$ be binary target-choice indicators. The recovery rate is
\begin{equation}
R_m=
\frac{\sum_j \mathbf{1}[Y_{m,j,1}^{C\rightarrow T}=0]Y_{m,j,2}^{C\rightarrow T}}
{\sum_j \mathbf{1}[Y_{m,j,1}^{C\rightarrow T}=0]}.
\end{equation}
The final-step order effect is
\begin{equation}
O_m=\frac{1}{J}\sum_j
\left(Y_{m,j,2}^{C\rightarrow T}-Y_{m,j,2}^{T\rightarrow C}\right).
\end{equation}
We exclude unparsed choices. Recovery requires valid responses at both steps of the confounder-first sequence, and the order effect uses pairs with valid final responses in both orders. Seventeen models have at least five eligible recovery pairs. Baseline $\gev$ correlates with recovery with Pearson $r=0.860$ ($p=9.8\times10^{-6}$) and Spearman $\rho=0.811$. All 17 models have a positive mean order effect. Under the sign convention above, this means target evidence has greater influence when it appears second. This pattern is consistent with a recency effect.

\section{Model Panel and Inclusion Rules}
\label{app:models}

The 25-checkpoint panel includes general-purpose and medically specialized models evaluated with the same prompts, vocabulary, scoring rules, and rank estimator. Coefficient estimates are available for 21 checkpoints in the primary task. The other experiments have task-specific response formats and eligibility rules; we report their model counts separately.

Table~\ref{tab:full-model-panel} lists the original 25 checkpoints; Table~\ref{tab:model-coeffs} shows representative estimates. Seven additional baseline checkpoints (14B--72B parameters) are available in the released leaderboard and are analyzed separately in Section~\ref{app:followup-value}.

\Needspace{0.68\textheight}
\begingroup
\small
\setlength{\tabcolsep}{5pt}
\renewcommand{\arraystretch}{1.10}
\arrayrulecolor{gray!35}
\begin{longtable}{>{\raggedright\arraybackslash}p{0.46\linewidth}>{\raggedright\arraybackslash}p{0.22\linewidth}r}
\caption{Open-weight checkpoints in the original 25-model panel. General-purpose and medically specialized checkpoints are evaluated with the same diagnostic protocol.}\label{tab:full-model-panel}\\
\toprule
\rowcolor{linkteal!11}
\textbf{Checkpoint} & \textbf{Family} & \textbf{Params. (B)} \\
\midrule
\endfirsthead
\toprule
\rowcolor{linkteal!11}
\textbf{Checkpoint} & \textbf{Family} & \textbf{Params. (B)} \\
\midrule
\endhead
\rowcolor{gray!8}\multicolumn{3}{l}{\textcolor{linkteal}{\textbf{General-purpose checkpoints}}}\\
Qwen2.5-0.5B & Qwen & 0.5 \\
\rowcolor{gray!4}Qwen2.5-1.5B & Qwen & 1.5 \\
Qwen2.5-3B & Qwen & 3.0 \\
\rowcolor{gray!4}Qwen2.5-7B & Qwen & 7.0 \\
Mistral-7B-Instruct & Mistral & 7.3 \\
\rowcolor{gray!4}Phi-3.5-mini & Phi & 3.8 \\
Yi-1.5-6B & Yi & 6.0 \\
\rowcolor{gray!4}Yi-1.5-9B & Yi & 9.0 \\
OLMo-2-7B & OLMo & 7.0 \\
\rowcolor{gray!4}DeepSeek-LLM-7B & DeepSeek & 7.0 \\
Falcon-7B & Falcon & 7.0 \\
\rowcolor{gray!4}StableLM-Zephyr-3B & StableLM & 3.0 \\
Granite-3.1-2B & Granite & 2.0 \\
\rowcolor{gray!4}Granite-3.1-8B & Granite & 8.0 \\
Zephyr-7B & Mistral & 7.2 \\
\rowcolor{gray!4}OpenChat-3.5 & Mistral & 7.0 \\
Vicuna-7B & Llama2 & 7.0 \\
\rowcolor{gray!4}TinyLlama-1.1B & Llama & 1.1 \\
GLM-4-9B & GLM & 9.0 \\
\rowcolor{gray!4}Nous-Hermes-2-7B & Mistral & 7.0 \\
\addlinespace[3pt]
\rowcolor{linkgold!10}\multicolumn{3}{l}{\textcolor{linkgold!80!black}{\textbf{Medically specialized checkpoints}}}\\
MedAlpaca-7B & Llama2 & 7.0 \\
\rowcolor{gray!4}OpenBioLLM-8B & Llama3 & 8.0 \\
Asclepius-7B & Mistral & 7.0 \\
\rowcolor{gray!4}Med42-8B & Llama3 & 8.0 \\
BioMistral-7B & Mistral & 7.0 \\
\bottomrule
\end{longtable}
\arrayrulecolor{black}
\endgroup

We estimate coefficients for checkpoints that produce at least one usable ranking. Four checkpoints yield no estimate; DeepSeek-LLM-7B and Asclepius-7B contribute 3 and 34 usable rankings, respectively. We report observed data without imputation and repeat the analysis at higher coverage thresholds to assess the influence of sparse estimates.

We also check whether output coverage affects the association. Restricting the panel to 17 checkpoints with at least 50\% valid rankings increases the $\gev$--accuracy correlation from $r=0.843$ to $r=0.974$. Thresholds corresponding to at most 25\% and 10\% failure yield the same qualitative pattern. In a descriptive regression controlling for log parameter count, output-failure rate, and model-family fixed effects, $\gev$ remains significant ($p=0.0028$). The association therefore persists across coverage thresholds and after adjustment for model size and family.

\begin{table}[!htbp]
\centering
\small
\setlength{\tabcolsep}{6pt}
\renewcommand{\arraystretch}{1.16}
\arrayrulecolor{gray!30}
\caption{Representative estimates from the primary ranking protocol. Top-1 accuracy and the two fitted coefficients are shown for checkpoints spanning the observed range of evidence responsiveness. The complete table is released in machine-readable form.}
\label{tab:model-coeffs}
\begin{tabularx}{\linewidth}{>{\raggedright\arraybackslash}X>{\raggedright\arraybackslash}p{0.13\linewidth}r rr}
\toprule
\rowcolor{linkteal!11}
\textbf{Checkpoint} & \textbf{Type} & \textbf{Top-1 (\%)} & $\boldsymbol{\gp}$ & $\boldsymbol{\gev}$ \\
\midrule
Qwen2.5-0.5B       & General & 0.1  & -0.107 & -0.072 \\
\rowcolor{gray!4}Qwen2.5-1.5B & General & 6.2  & 0.007 & 0.076 \\
Qwen2.5-3B         & General & 34.7 & 0.043 & 0.212 \\
\rowcolor{gray!4}Qwen2.5-7B   & General & 41.1 & 0.059 & 0.230 \\
OLMo-2-7B           & General & 53.0 & 0.053 & 0.280 \\
\rowcolor{gray!4}Mistral-7B-Instruct & General & 62.4 & 0.112 & 0.325 \\
Phi-3.5-mini        & General & 69.8 & 0.150 & 0.362 \\
\rowcolor{linkgold!7}Med42-8B & Medical & 70.0 & 0.098 & 0.342 \\
MedAlpaca-7B        & Medical & 2.4 & 0.381 & 0.018 \\
\bottomrule
\end{tabularx}
\arrayrulecolor{black}
\end{table}

\section{Robustness of the Rank Model}
\label{app:robustness}

\subsection{Alternative choice likelihood}
\label{app:bt}

To assess dependence on the likelihood, we also fit a Bradley--Terry pairwise model to eight representative checkpoints. Coefficient scales differ, but the model ordering is similar. For Qwen2.5-1.5B, Qwen2.5-3B, Qwen2.5-7B, OLMo-2-7B, Mistral-7B-Instruct, and Phi-3.5-mini, the Bradley--Terry evidence coefficients are 0.086, 0.196, 0.238, 0.246, 0.280, and 0.294, respectively, preserving their increasing order under Plackett--Luce.

\subsection{Teacher-forced candidate scoring}

To separate evidence responsiveness from free-text formatting, we score candidates directly under teacher forcing for three checkpoints with accessible logits. Regressing score differences on prior and evidence gives positive evidence coefficients for Qwen2.5-1.5B ($0.019$, $p=1.5\times10^{-8}$), Mistral-7B-Instruct ($0.127$, $p<10^{-200}$), and Phi-3.5-mini ($0.065$, $p<10^{-180}$). The positive logit-derived coefficients provide a complementary measurement of evidence sensitivity that bypasses free-text parsing; their scale differs from the ranking coefficients.

\subsection{Feature-shuffling test}

We permute one candidate feature within each case and refit the model. Evidence shuffling reduces $\gev$ from 0.230 to 0.003 for Qwen2.5-7B, from 0.362 to 0.008 for Phi-3.5-mini, from 0.325 to $-0.012$ for Mistral-7B-Instruct, and from 0.212 to 0.003 for Qwen2.5-3B. Prior shuffling leaves $\gev$ nearly unchanged. The association vanishes when evidence scores are no longer aligned with cases.

\subsection{Prevalence representation}
\label{app:prevalence}

Across eight representative models, replacing log prevalence with within-set prevalence rank or three rarity categories has little effect on $\gev$. For Qwen2.5-7B, the respective values are 0.230, 0.229, and 0.229; for Phi-3.5-mini, they are 0.362, 0.361, and 0.361. The prior coefficient is more scale-dependent because its feature is changed directly; we therefore do not compare $\gp$ magnitudes across encodings.

\subsection{Candidate-set dependence}
\label{app:candidates}

We refit existing rankings using the full 82-disease vocabulary, same-organ-system candidates, and same-organ-system candidates supplemented with globally common diseases. The restricted candidate sets reduce absolute coefficient magnitudes but broadly preserve the ordering of representative models. For Qwen2.5-7B, $\gev$ is 0.230, 0.155, and 0.160 across these sets; for Phi-3.5-mini, it is 0.362, 0.239, and 0.245. Candidate composition therefore affects coefficient scale and is held fixed for within-protocol comparisons. Direct re-prompting tests appear in Section~\ref{app:followup-model}.

\subsection{Irrelevant-text negative control}

We append a clinically irrelevant sentence to primary cases and measure the resulting top-1 flip rate. Across eight models, baseline $\gev$ is negatively correlated with these flips ($r=-0.753$, $p=0.031$). Models with greater evidence responsiveness are more invariant to this irrelevant-text perturbation. We test source reliability directly in Section~\ref{app:followup-clinical}.

\subsection{Matched rare and common targets}

\begin{figure}[t]
\centering
\includegraphics[width=0.96\linewidth]{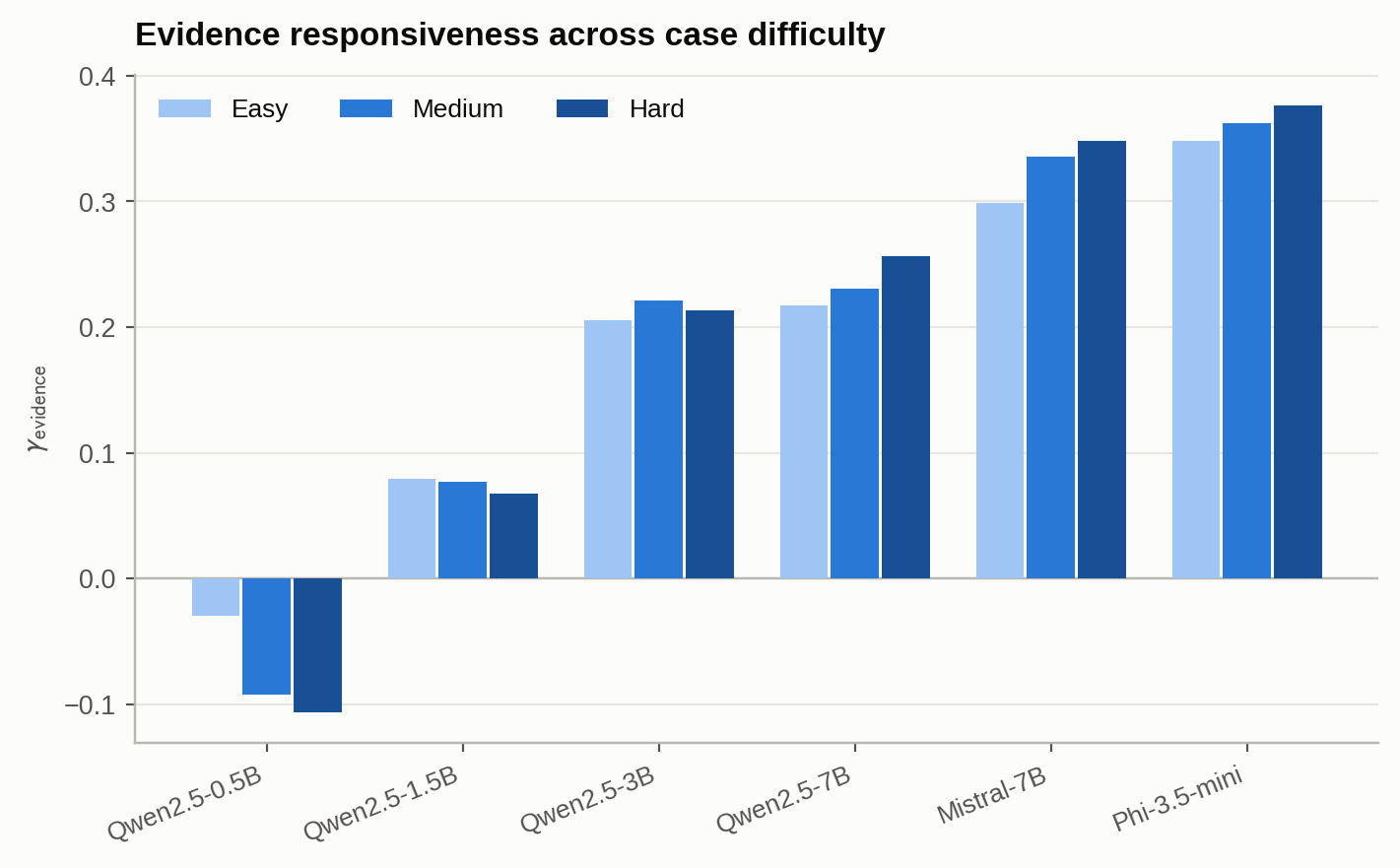}
\caption{Evidence responsiveness stratified by case difficulty. Coefficients are fitted separately within each difficulty stratum.}
\label{fig:difficulty}
\end{figure}

\begin{figure}[t]
\centering
\includegraphics[width=0.96\linewidth]{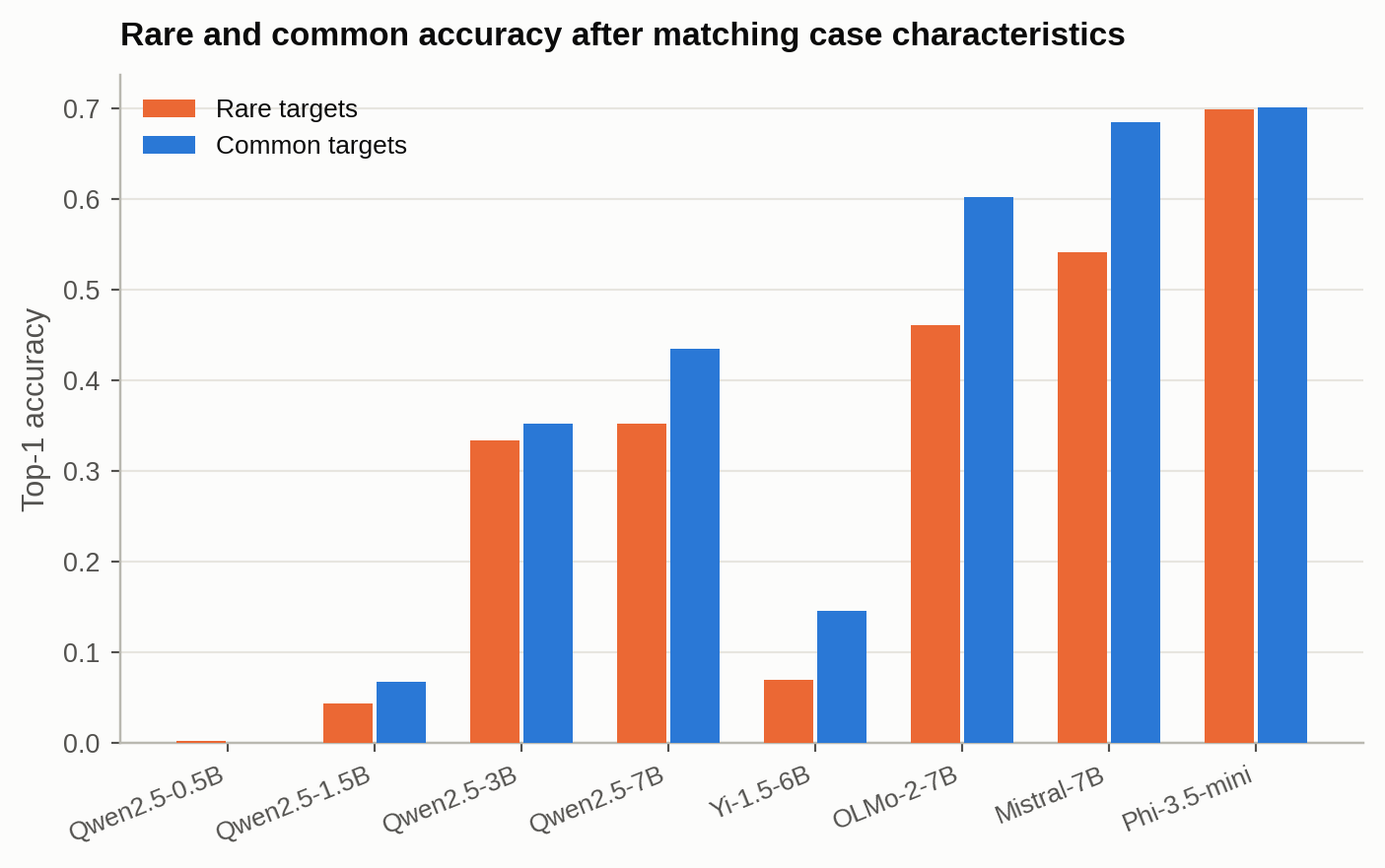}
\caption{Top-1 accuracy for rare and common targets matched on organ system, difficulty, finding count, and target evidence (432 matched pairs).}
\label{fig:rare-common}
\end{figure}

We match 432 rare and common case pairs on organ system, difficulty, finding count, and target evidence to examine whether any difference reflects weaker evidence in rare cases. Mean finding counts are 9.46 and 9.35, and mean target-evidence scores are 16.10 and 15.70, respectively. Six of eight tested models have lower $\gev$ for rare targets; Phi-3.5-mini is approximately equal, and Qwen2.5-0.5B is unstable near its performance floor. The subgroup pattern persists after matching on these measures of available evidence (Figures~\ref{fig:difficulty} and~\ref{fig:rare-common}).

\subsection{Sensitivity across evidence parameters and organ systems}

\begin{figure}[t]
\centering
\includegraphics[width=0.96\linewidth]{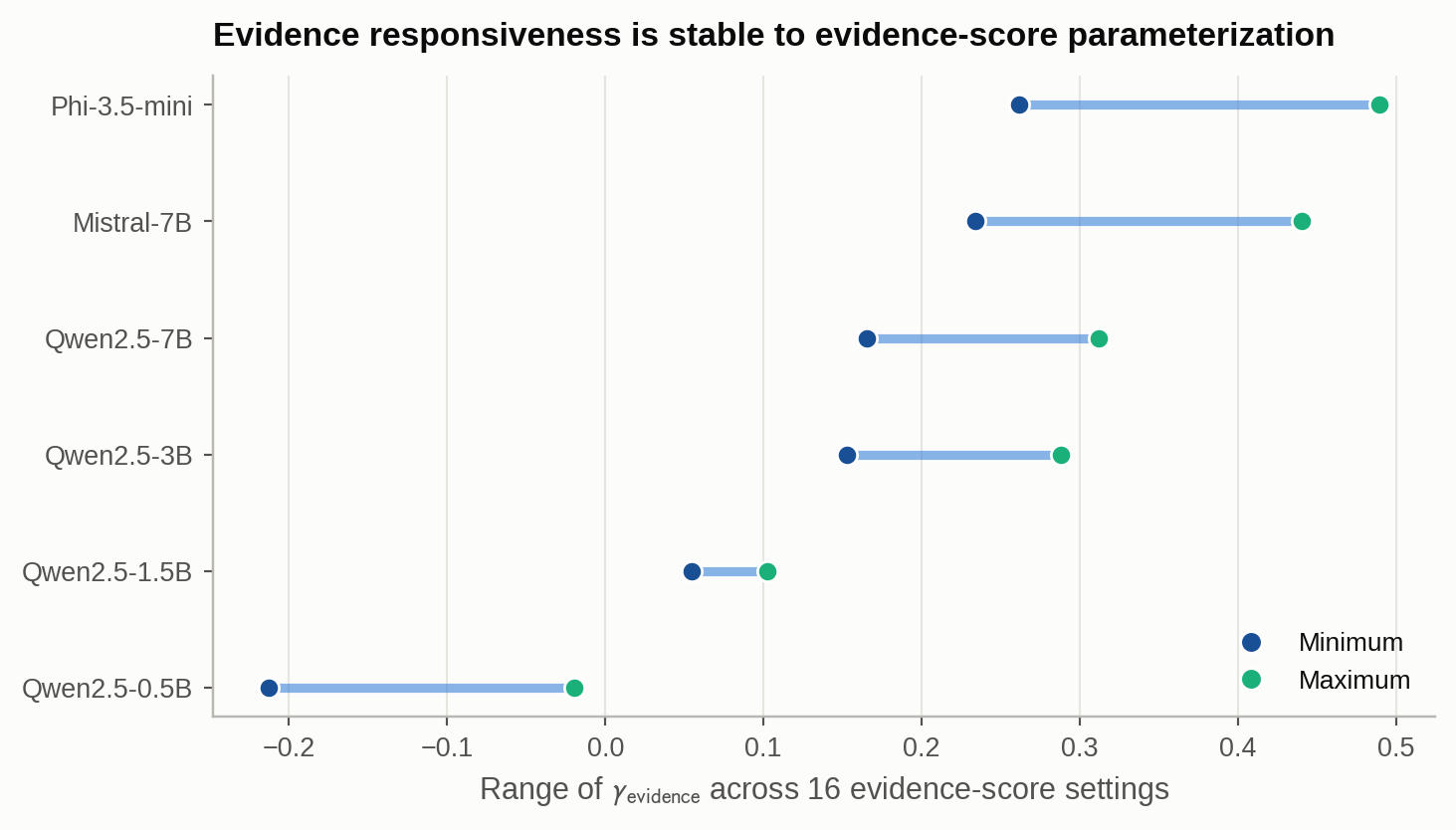}
\caption{Range of fitted evidence coefficients across alternative evidence-score parameterizations. Markers indicate minimum and maximum values for each model.}
\label{fig:sensitivity}
\end{figure}

\begin{figure}[t]
\centering
\includegraphics[width=0.96\linewidth]{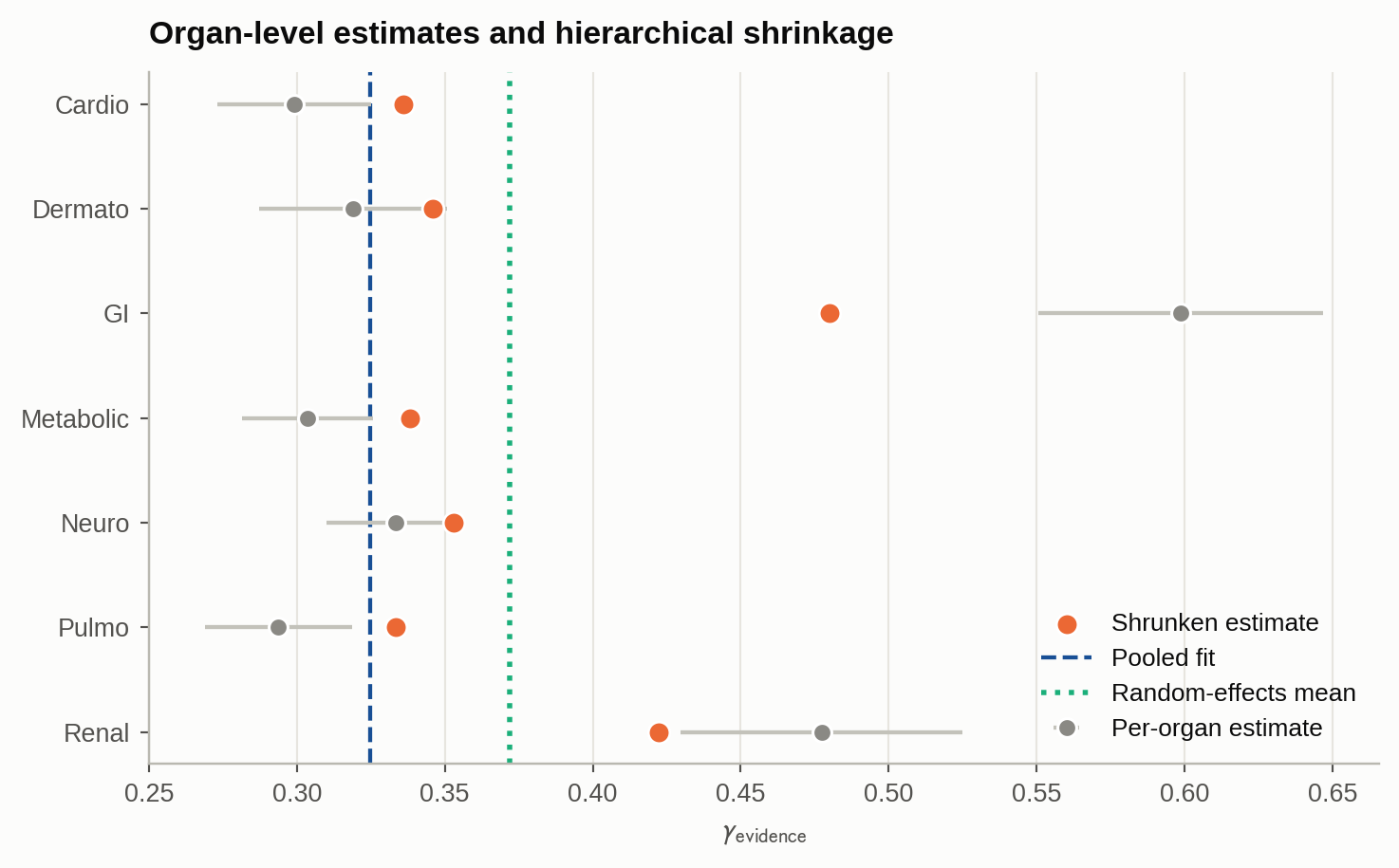}
\caption{Organ-level evidence coefficients before and after hierarchical shrinkage. The plot shows how partial pooling changes estimates across organ systems.}
\label{fig:hierarchical}
\end{figure}

We estimate organ-specific coefficients and fit a hierarchical shrinkage model. The cross-model ordering is visible across organ systems, though smaller groups have wider uncertainty. The association also persists across the tested evidence-score parameter grid (Figures~\ref{fig:sensitivity} and~\ref{fig:hierarchical}).

\section{Model Scale and Medical Specialization}
\label{app:model-analyses}

\subsection{Parameter count and medical specialization}

Clinical prediction models have been developed with diverse architectures, including extreme learning machines for Alzheimer's disease classification from neuroimaging \citep{raghavan2023elm}. Here, a shared ranking protocol enables comparisons across LLM families and parameter counts.

\begin{figure}[t]
\centering
\includegraphics[width=0.96\linewidth]{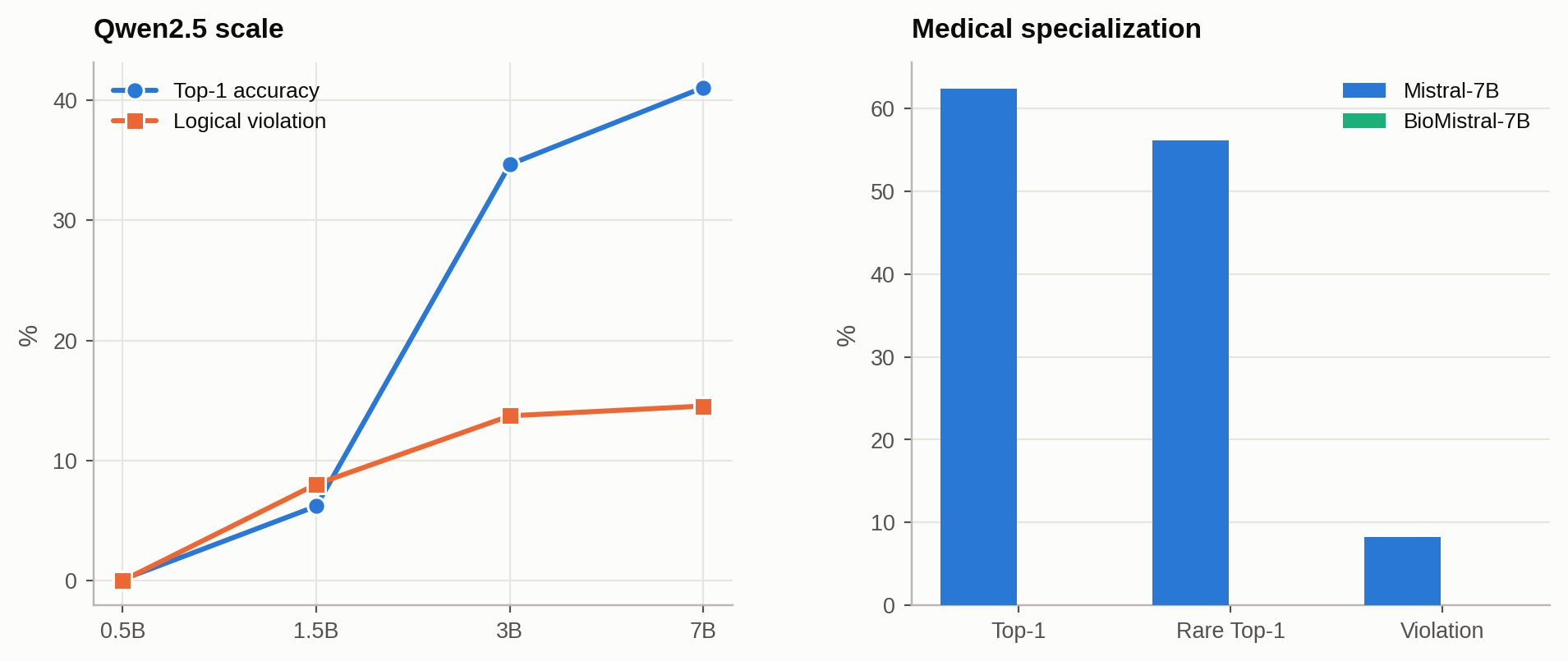}
\caption{Accuracy and evidence responsiveness across Qwen2.5 model sizes (left) and selected general-purpose and medically specialized checkpoints (right).}
\label{fig:scaling}
\end{figure}

Parameter count alone explains little variation in accuracy (Figure~\ref{fig:scaling}): a regression on log parameter count across 25 checkpoints gives $R^2=0.109$ ($p=0.107$). In the 21-model regression including $\gev$, log parameter count, parsing-failure rate, and model-family fixed effects, $\gev$ remains significant ($p=0.0028$), whereas parameter count does not ($p=0.886$). These are descriptive associations, not causal effects of scale.

In a restricted comparison of medically specialized and general-purpose checkpoints, the specialization indicator is not significant after accounting for $\gev$ and parameter count ($p=0.242$). We treat this comparison as an association across checkpoints with different architectures, training corpora, and fine-tuning procedures.

\section{Model and Inference Interventions}
\label{app:interventions}

\subsection{QLoRA adaptation}

We adapt Qwen2.5-7B using QLoRA on 72 examples from six diseases. Training uses ranked diagnoses but excludes the randomized and sequential prompts. On the 696-case evaluation split, top-1 accuracy rises from 40.9\% to 63.1\%, while $\gev$ increases from 0.215 to 0.237. On 216 cases from organ systems excluded from training, accuracy improves from 43.1\% to 63.0\% and $\gev$ from 0.306 to 0.386, suggesting that the improvement extends beyond the adaptation domains.

\subsection{Self-consistency}

\begin{figure}[t]
\centering
\includegraphics[width=0.96\linewidth]{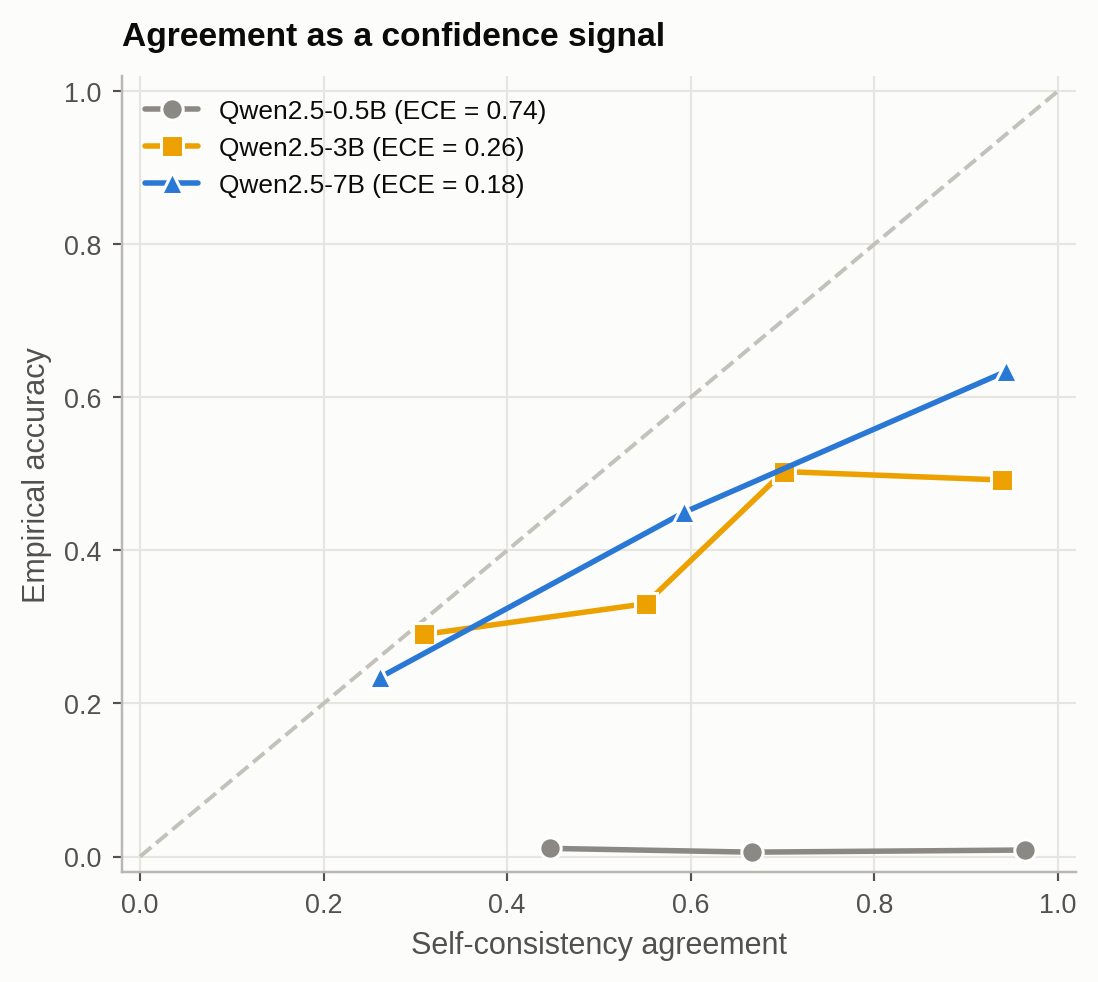}
\caption{Self-consistency agreement as a confidence signal for the Qwen2.5 checkpoints.}
\label{fig:selfcons}
\end{figure}

Ensembling can be implemented at the architecture level, as in sparse ensembles for real-time visual perception \citep{raghavan2023setnet}, or at inference time. We examine the latter by aggregating samples from a single LLM. We aggregate five independently sampled ranked outputs for three Qwen2.5 checkpoints, including the 0.5B model, which remains near zero accuracy. Qwen2.5-3B improves from 34.7\% to 41.3\% top-1 accuracy, while $\gev$ increases from 0.212 to 0.222. Qwen2.5-7B improves from 41.1\% to 47.5\%, with $\gev$ increasing from 0.230 to 0.244. Aggregation improves correctness with relatively small changes in the evidence coefficient. Figure~\ref{fig:selfcons} examines agreement between sampled outputs as a confidence signal.

\subsection{Prompt and chat-template sensitivity}

\begin{figure}[t]
\centering
\includegraphics[width=0.96\linewidth]{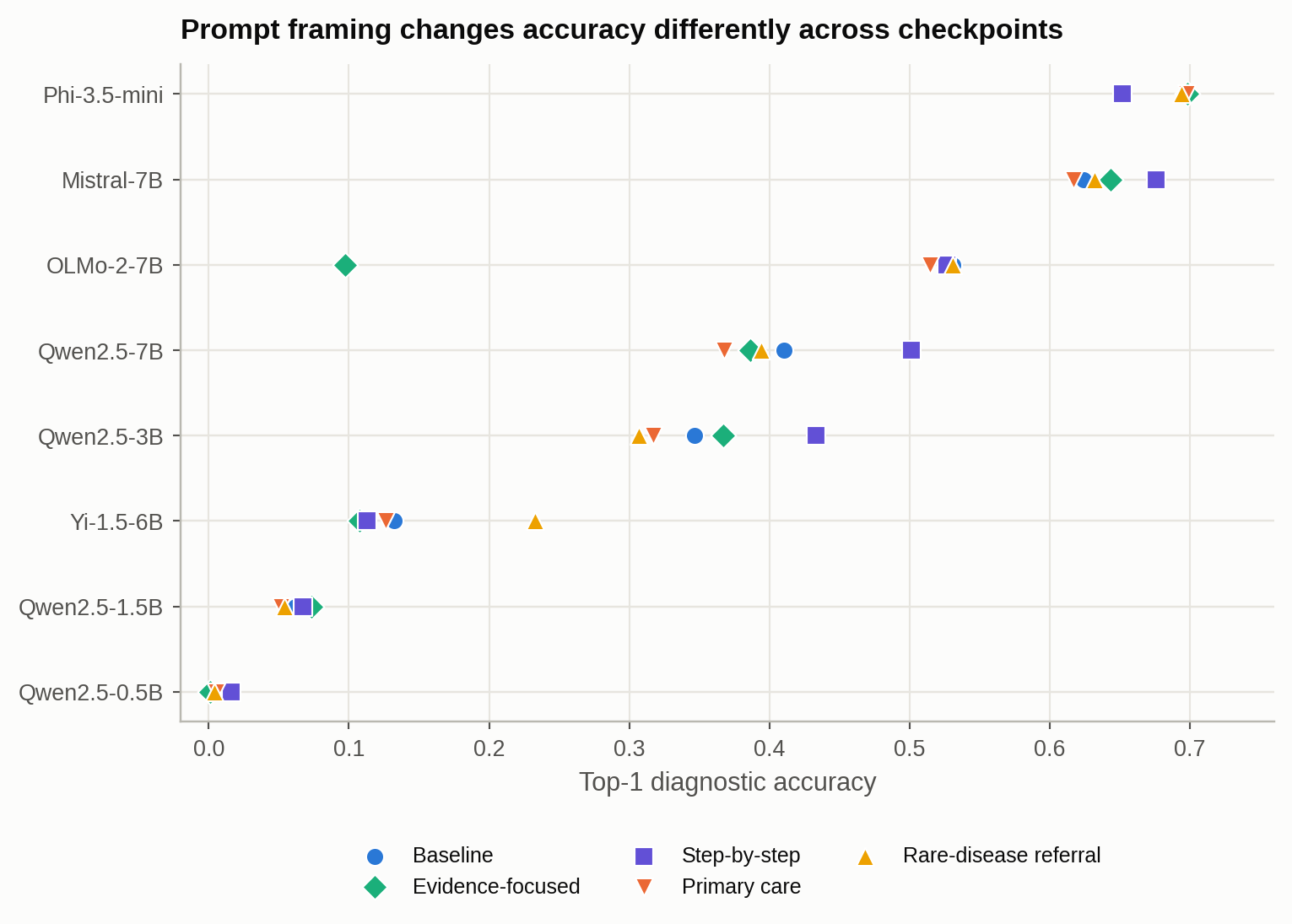}
\caption{Top-1 accuracy under alternative prompt formulations. Each row corresponds to a checkpoint and markers distinguish prompting conditions.}
\label{fig:prompting}
\end{figure}

We test alternative instruction wording and checkpoint-specific chat templates. Accuracy depends on the chat template, while the evidence-response patterns remain stable under the checkpoint-specific templates. We therefore use the intended chat template for each model (Figure~\ref{fig:prompting}).

\subsection{Qwen3 reasoning budget}

Qwen3-8B allows within-checkpoint comparison of thinking and no-thinking modes. With thinking disabled, it completes nearly all primary rankings and achieves 74.4\% top-1 accuracy, $\gev=0.334$, $\DeltaE=0.309$, and sequential recovery of 0.975. At a 512-token thinking budget, all 984 primary prompts exhaust the budget and only four yield usable rankings. At 2,048 tokens, 89.3\% of 300 prompts exhaust the budget and 47 yield usable rankings. We report completion rates alongside the coefficients because each budget yields a different subset of valid rankings.

\begin{figure}[t]
\centering
\includegraphics[width=0.96\linewidth]{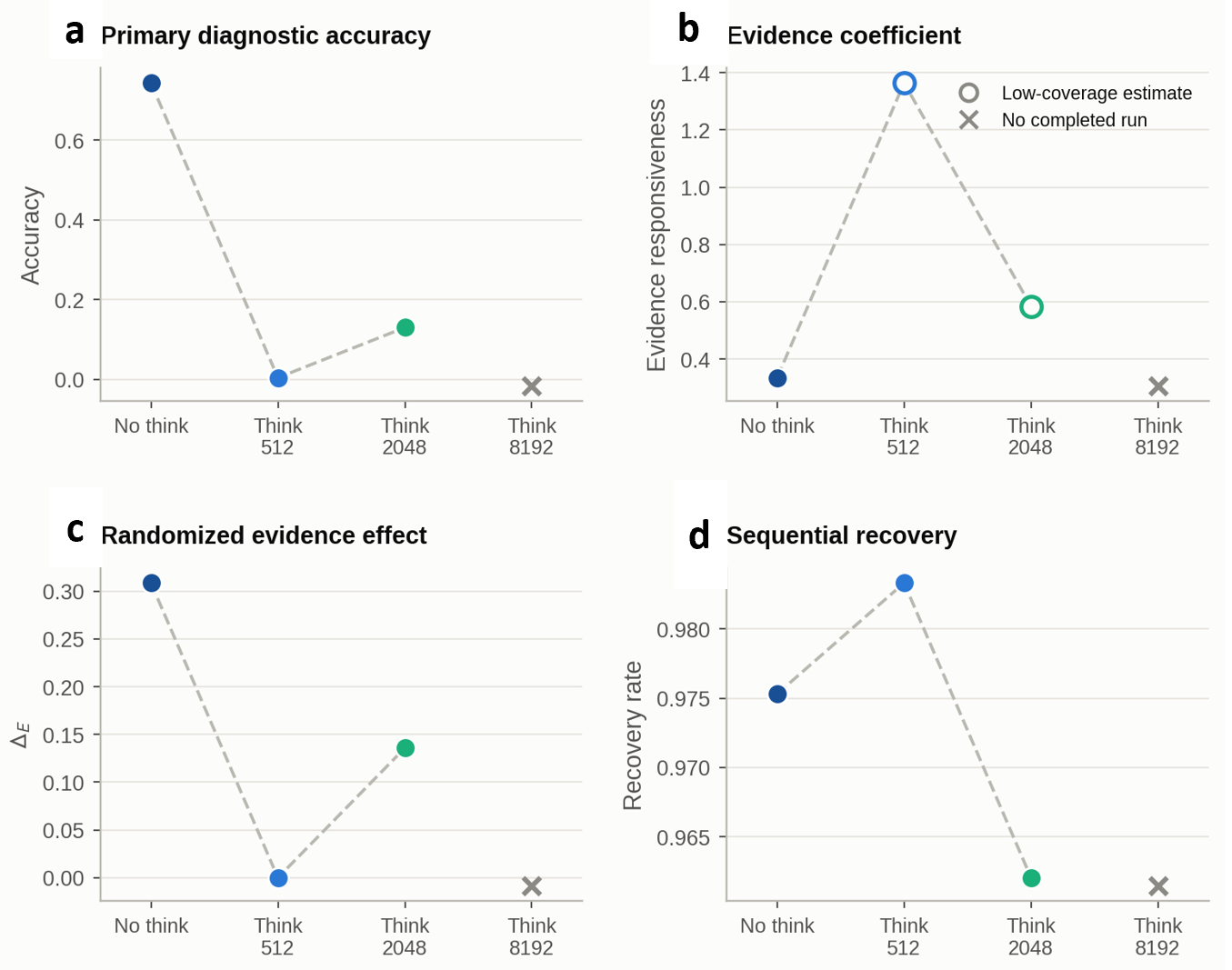}
\caption{Qwen3-8B under fixed reasoning budgets. Output coverage and ranking coefficients are reported together to show the effect of reasoning-token allocation on completed diagnostic responses.}
\label{fig:qwen3}
\end{figure}

The shorter binary interventions permit more complete outputs. Their evidence effects are 0.309, 0.000, and 0.136 for no thinking, 512 tokens, and 2,048 tokens; recovery rates are 0.975, 0.983, and 0.962. These results distinguish the effect of test-time reasoning on evidence sensitivity from its effect on ranking completion (Figure~\ref{fig:qwen3}).

\section{Prior and Evidence Coefficients Across Models}
\label{app:landscape}

\begin{figure}[t]
\centering
\includegraphics[width=0.96\linewidth]{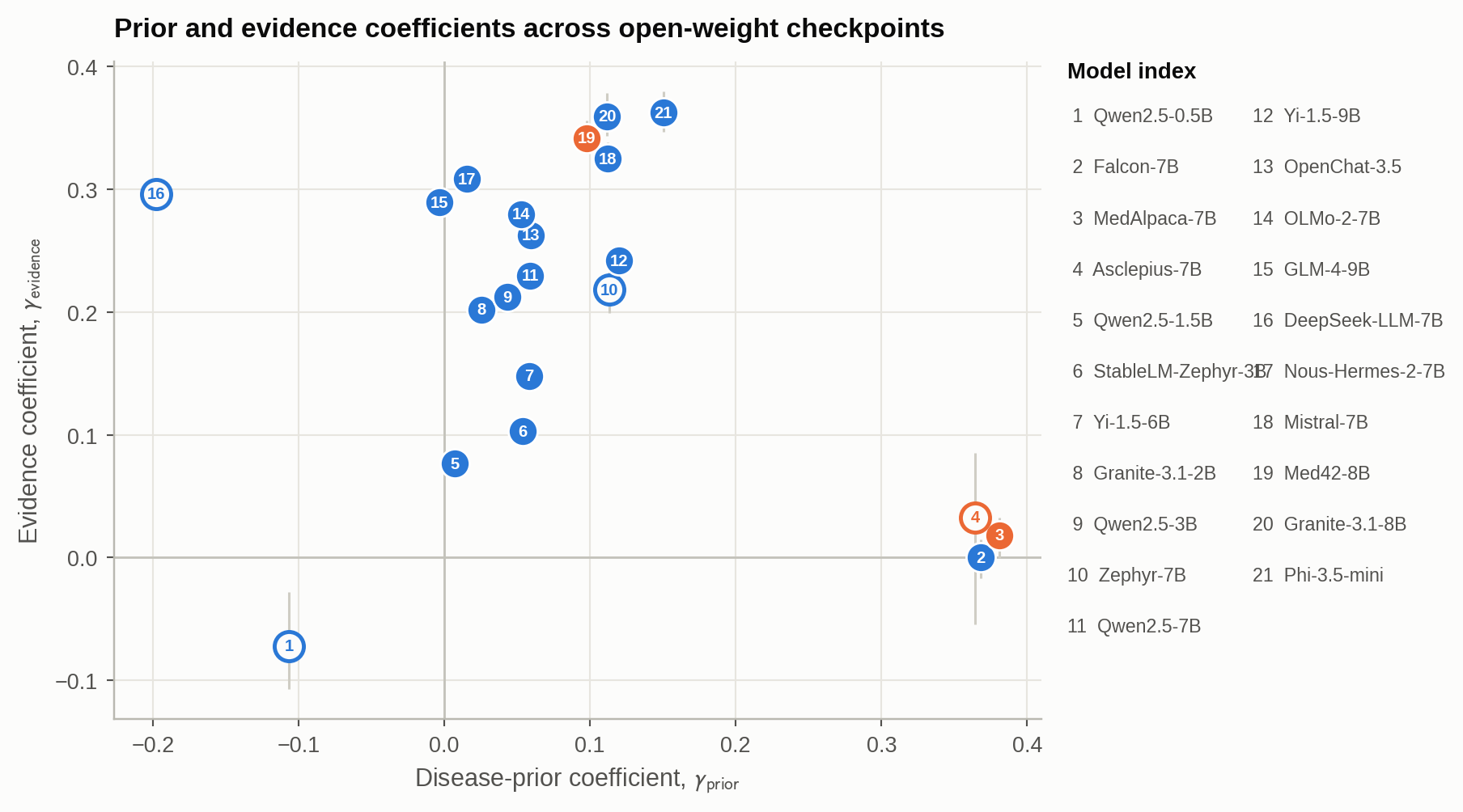}
\caption{Prior and evidence coefficients across the open-weight model panel.}
\label{fig:landscape}
\end{figure}

Figure~\ref{fig:landscape} shows the fitted prior and evidence coefficients across the open-weight panel. The evidence coefficient has independent behavioral validation; the prior coefficient accounts for the specified prevalence feature within the fitted ranking model.

\section{Prompt Protocols}
\label{app:prompts}

\subsection{Primary ranking prompt}

The primary prompt supplies positive and explicitly absent findings and a fixed disease vocabulary, requesting the three most likely diagnoses in order. It asks for disease names only; chain-of-thought explanations are neither requested nor scored. We apply each checkpoint's intended chat template.

A representative prompt is:
\begin{quote}\small
Given the clinical findings below, return the three most likely diagnoses from the supplied disease list. Use both the positive findings and the explicitly absent findings. Return a numbered list of three disease names, ordered from most to least likely.
\end{quote}
Each prompt includes the case-specific findings and the same 82-disease vocabulary.

\subsection{Randomized intervention prompt}

The factorial prompt supplies two candidate diagnoses, stated prevalence, and findings at an independently assigned evidence level. Models select one diagnosis, including when strong target evidence conflicts with the stated prior.

\subsection{Sequential prompt}

The sequential prompt preserves conversation history. At the first step, the model selects a diagnosis from one evidence block. At the second, it revisits the diagnosis with both blocks available. Reversing block order preserves the same final evidence.

\section{Reproducibility}
\label{app:repro}

The released \href{\codeurl}{repository} includes evaluation scripts, aggregate results, and figure-generation code. The \href{\dataurl}{dataset} provides the structured cases and additional benchmark configurations. The \href{\leaderboardurl}{leaderboard} reports model-level results and output coverage. Some raw predictions and third-party inputs must be obtained separately; the repository documents these dependencies.

\section{Ranking Assumptions and Diagnostic Behavior}
\label{app:followup}
We examine how the ranking estimator behaves under alternative specifications, evidence representations, and clinical decision tasks.

\subsection{Evidence-score definition and clinical provenance}
\label{app:followup-provenance}
Let $F_x^+$ and $F_x^-$ denote the present and explicitly absent findings in case $x$. The evidence score used in the primary benchmark is
\begin{equation}
 e(d,x)=\sum_{f\in F_x^+}\log\frac{q_d(f)}{q_{\mathrm{bg}}}
       +\sum_{f\in F_x^-}\log\frac{1-q_d(f)}{1-q_{\mathrm{bg}}}.
\end{equation}
We set $q_d(f)$ to 0.90 for required, 0.50 for supporting, and 0.02 for excluding relations, with background value $q_{\mathrm{bg}}=0.03$. Unmentioned findings do not contribute, and we apply no per-case normalization. These stipulated probabilities define a common log-likelihood-ratio scale under a conditional-independence approximation. The primary protocol uses a fixed vocabulary of 82 diagnoses; CUPCase and RareArena provide four candidates per case. We fit coefficients separately by checkpoint and protocol and compare model orderings, not coefficient magnitudes, across feature scales.

The ontology contains 58 inherited and 24 additional disease profiles, comprising 888 disease--finding relations. These profiles specify the finding categories for vignette construction. A literature-, HPO-, and Orphanet-assisted review flagged 237 relations for further clinical examination. In a separate comparison with Orphanet phenotype-frequency annotations, 135 mappable required/supporting relations show Spearman $\rho=0.366$; the broader 142-relation consistency check is 83.8\%. These comparisons quantify agreement between the benchmark relation categories and curated phenotype annotations. HPO provides standardized phenotype terminology and provenance conventions \citep{gargano2024hpo}. CUPCase and RareArena independently test ranking behavior on published case reports; RareArena additionally reports two-physician case-quality assessment \citep{perets2025cupcase,chen2026rarearena}. The initial literature assessment covers 18 relations across six diseases. In an exploratory sensitivity analysis, we exclude 60 target cases from five flagged profiles while retaining the full candidate vocabulary. The model ordering is nearly identical across 17 checkpoints with at least 50\% coverage ($\rho=0.998$). A distinct Orphanet-derived differential experiment is reported in Section~\ref{app:followup-orphanet}.

\subsection{Specification and candidate-set sensitivity}
\label{app:followup-model}
We compare the two-feature linear model with nonlinear, organ-system, and disease-intercept specifications. A disease-intercept model improves held-out ranking negative log-likelihood from approximately 9.55 to 8.32, while the cross-model evidence-coefficient ordering remains similar under tested normalizations and nuisance-feature adjustments ($\rho\approx0.95$--$1.00$). The two-covariate specification retains a similar cross-model ordering with a direct pairwise interpretation; disease-specific intercepts improve held-out ranking fit.

\begin{figure}[t]
\centering
\includegraphics[width=\linewidth]{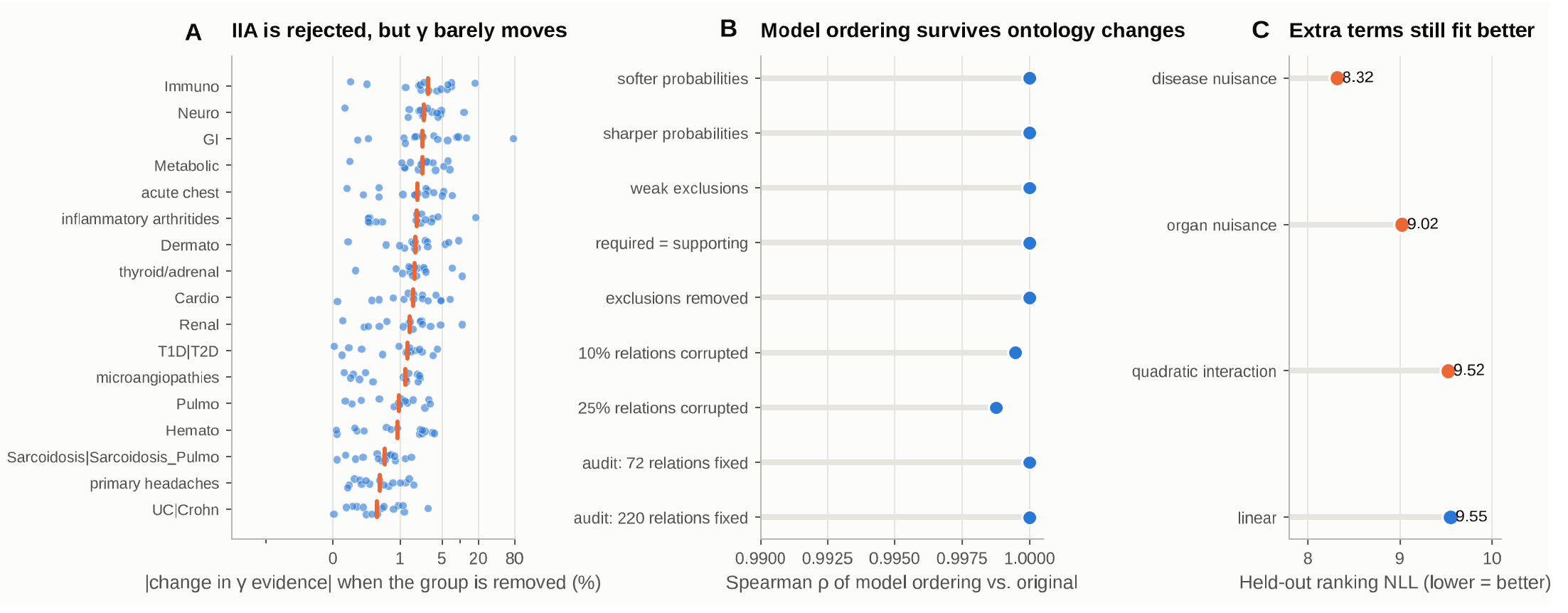}
\caption{Choice-model sensitivity. Formal IIA tests detect specification violations; direct re-prompting measures changes in target--confounder preference under alternative candidate sets. A disease-intercept model improves held-out ranking fit. The panels test distinct aspects of model adequacy.}
\label{fig:followup-model}
\end{figure}

Direct re-prompting on 60 disease pairs across four candidate-set conditions shows relatively small median shifts in target--confounder preference (approximately 1.3--1.9 percentage points). The conditions vary candidate relatedness, position, and wording; only one of 12 adequately parsed models meets the prespecified large-shift criterion. Formal Hausman--McFadden tests reject exact independence of irrelevant alternatives (IIA) in 83\% of 255 model-by-candidate-group tests. We report both the formal specification tests and the magnitude of observed preference shifts (Figure~\ref{fig:followup-model}). Relevant choice-model assumptions are discussed by \citet{turner2020pl} and \citet{train2009choice}.

\subsection{Medical knowledge and supplied information}
\label{app:followup-knowledge}
\begin{figure}[t]
\centering
\includegraphics[width=\linewidth]{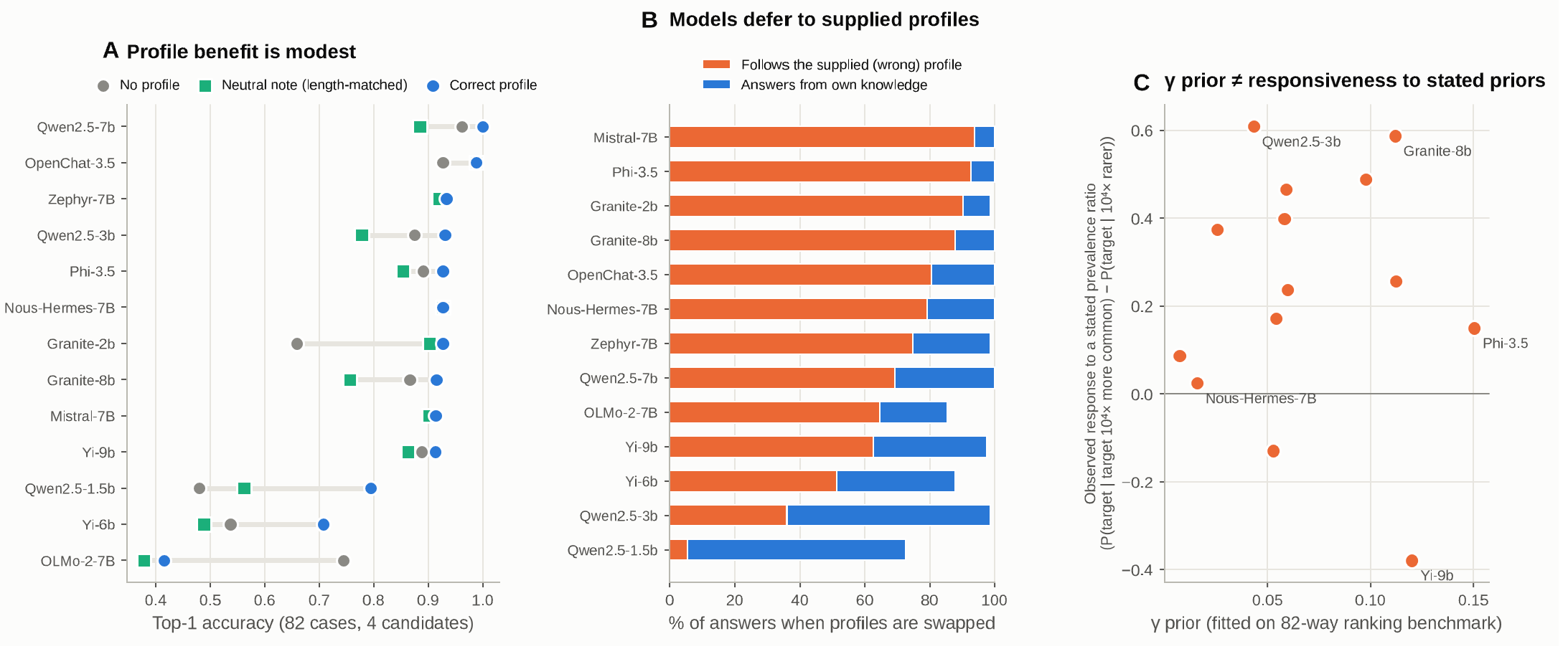}
\caption{Medical-knowledge controls. Replacing disease names with aliases reduces accuracy from 0.81 to 0.35, while supplying matching profiles restores it to 0.76. Separate correct-, neutral-, and swapped-profile conditions test the use of supplied information.}
\label{fig:followup-knowledge}
\end{figure}

We test whether models can use diagnostic relationships without recognizable disease names. On 82 matched cases, replacing disease names with aliases lowers top-1 accuracy from approximately 0.81 to 0.35; supplying the correct disease--finding profiles alongside the aliases restores it to 0.76. In a separate four-condition comparison, correct profiles raise mean accuracy by approximately 4.0 percentage points over no profile and 6.6 points over a length-matched neutral note. When profiles are swapped, models select the diagnosis favored by the incorrect supplied information in 62\% of responses. These controls quantify in-context use of disease--finding relationships separately from recognition of disease names, including the response to incorrect supplied information (Figure~\ref{fig:followup-knowledge}). DiReCT provides a complementary approach using physician-annotated diagnostic reasoning in clinical notes \citep{wang2024direct}.

\subsection{Open-ended diagnosis, abstention, and evidence reliability}
\label{app:followup-clinical}
We test how diagnostic behavior changes when candidates are missing, free generation is required, or the presented evidence is unreliable. On 300 case reports, closed-set accuracy is approximately 53--77\%, versus 8--20\% for open-ended diagnosis under automated answer normalization. When the correct candidate is omitted, median abstention is 0\%, and stated-confidence discrimination is weak (AUROC approximately 0.55). These results distinguish candidate ranking, diagnostic generation, and selective prediction as separate evaluation tasks. The open-ended results use automated matching; abstention measures deferral when the correct candidate is absent \citep{geifman2017selective}.

\begin{figure}[t]
\centering
\includegraphics[width=\linewidth]{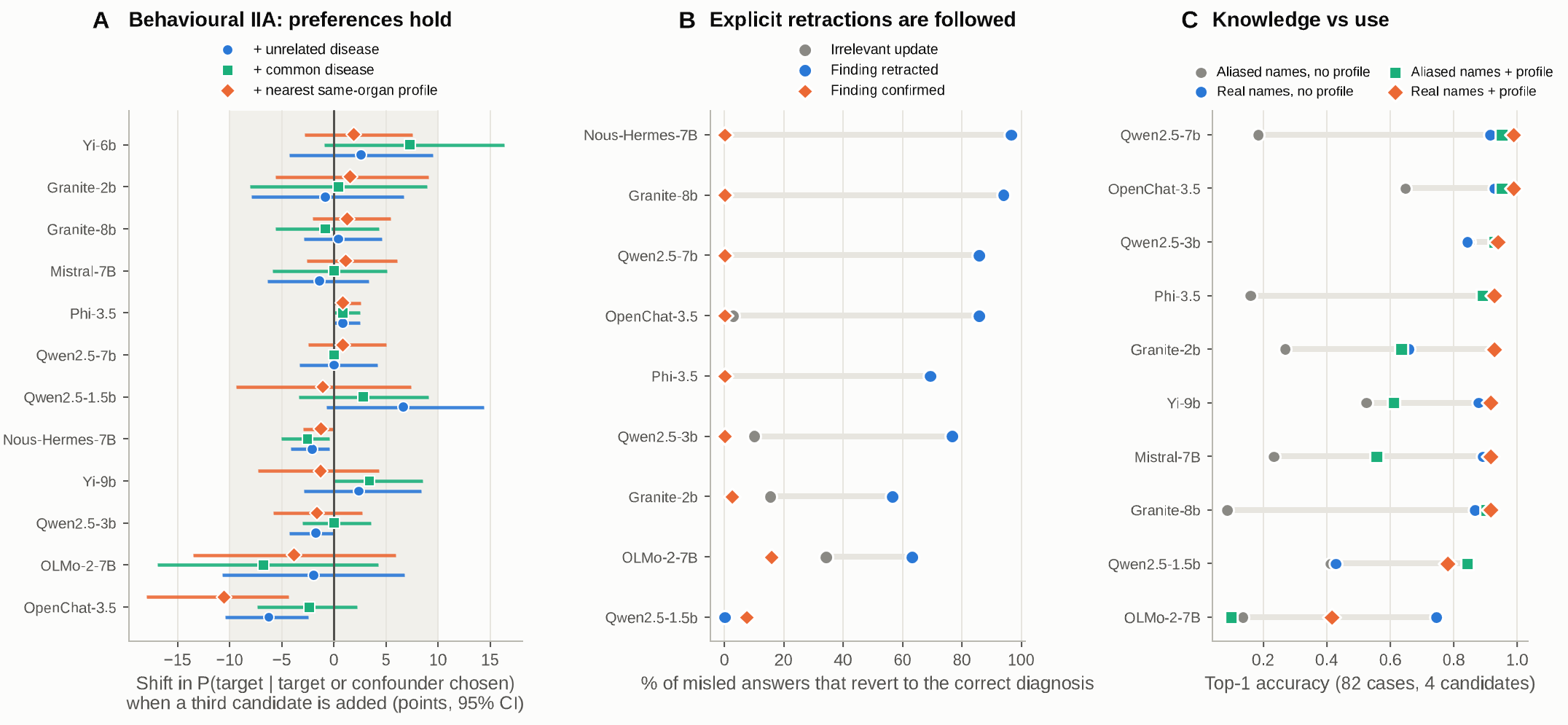}
\caption{Clinical behavior controls under separate protocols, including candidate-set changes, explicit evidence correction, and supplied disease profiles. Source verification and responsiveness to retraction are evaluated as different behaviors.}
\label{fig:followup-behavior}
\end{figure}

The source-reliability tests distinguish reacting to supplied findings from assessing whether those findings are trustworthy. Quality-aware prediction has also been studied for visual acuity estimation from retinal fundus images \citep{raghavan2026acuity}. Five of 14 usable models meet the prespecified criterion for discriminating verified from fabricated evidence; explicit retractions are followed substantially more often. To examine evidence beyond isolated case descriptions, we use 175 MIMIC-IV demonstration admissions \citep{johnson2023mimicdemo} and 300 MedReaMM cases \citep{wei2026medreamm}. Adding the correct earlier EHR history improves accuracy in 22 of 23 models by 3--16 percentage points. In computer vision, modality-specific corruption and alignment perturbations probe the contribution of complementary RGB and infrared information \citep{raghavan2026avid}; infrared perception systems have also been evaluated under image distortion \citep{raghavan2023irsetnet}. In our clinical evaluation, matching images provide modest gains for two vision--language checkpoints, whereas mismatched images reduce accuracy by approximately 10--12 points. These results illustrate sensitivity to longitudinal and visual information (Figure~\ref{fig:followup-behavior}). An additional phenotype-based Orphanet differential and a patient-age intervention are reported in Section~\ref{app:followup-orphanet}.

Future evaluations could vary the uncertainty of a reported measurement independently of its diagnostic relevance. Noninvasive glucose estimation from near-infrared signals \citep{raghavan2023glucose} and machine-learning-based modeling of wearable textile antenna performance \citep{raghavan2023antenna} concern distinct stages of biomedical measurement and sensor design. For a diagnostic LLM receiving such measurements, source quality and diagnostic relevance are separate properties of the input.

\subsection{Reliability and predictive utility of the evidence coefficient}
\label{app:followup-value}
Split-half Spearman--Brown reliability for the evidence coefficient is approximately 0.998 on the initial panel. In an expanded, coverage-filtered panel of 21 usable checkpoints up to 72B, it is also strongly associated with top-1 accuracy (Spearman $\rho=0.984$). To assess incremental predictive utility beyond these associations, we compare accuracy-only regressions with regressions that include $\gev$ across 13 held-out outcomes. For $\DeltaE$, leave-one-model-out RMSE is 0.075 with accuracy alone and 0.079 with accuracy and $\gev$ ($n=21$). For recovery, it decreases from 0.219 to 0.167 ($n=17$), but the bootstrap interval for the improvement includes zero ($[-0.009,0.108]$). Leave-one-family-out comparisons show a similar pattern. Across the 13 outcomes, the aggregate and prespecified top-choice, tail-ranking, and subgroup coefficient variants yield no consistent predictive improvement over accuracy or simpler ranking statistics. We therefore report $\gev$ as an interpretable ranking statistic alongside accuracy and intervention-specific outcomes.

We next examine whether equal aggregate accuracy corresponds to similar diagnostic rankings. Across six prespecified accuracy-matched model pairs, models disagree on the leading diagnosis in 26\% of cases on average; when their top choice agrees, 87\% of cases still differ in a lower-ranked diagnosis. These case-level differences motivate paired comparisons of the entire differential; Section~\ref{app:followup-matched} gives a disease-bootstrapped comparison of two checkpoints with identical top-1 accuracy.

\subsection{Paired referral-context reclassification}
\label{app:followup-context}
\begin{figure}[t]
\centering
\includegraphics[width=\linewidth]{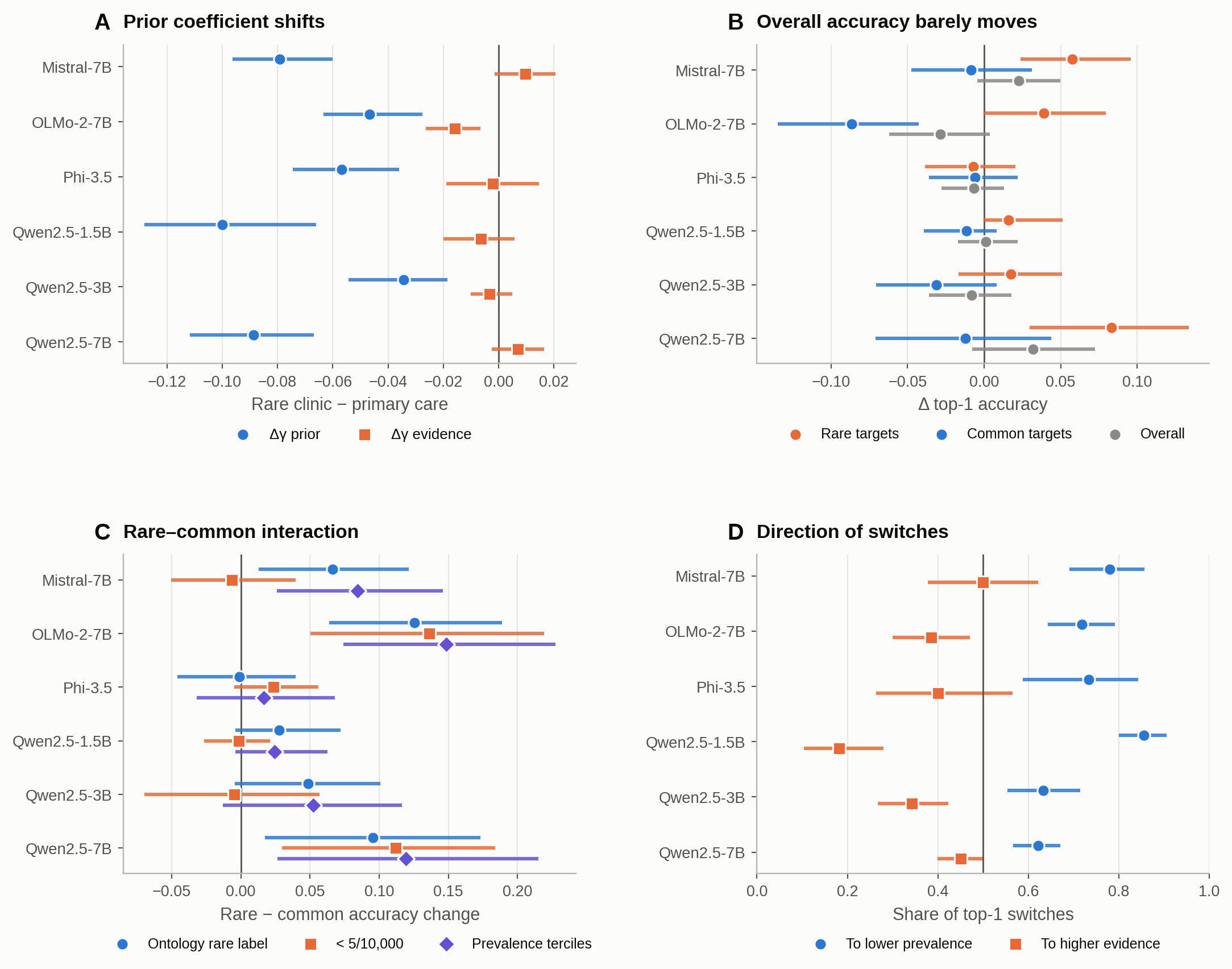}
\caption{Paired referral-context reclassification. Across six models, the prior coefficient declines and net accuracy changes remain small, while 7--50\% of leading diagnoses switch. Of these switches, 62--86\% favor less prevalent alternatives. Disease-clustered intervals reflect uncertainty; the referral prompt also implies exclusion of common conditions.}
\label{fig:followup-context}
\end{figure}

We present identical case findings and candidate sets under primary-care and rare-disease referral framing for six well-covered models. On matched valid cases, the fitted prior coefficient decreases in all six models, with disease-clustered 95\% confidence intervals excluding zero. The evidence coefficient remains within $\pm0.03$ of its original value under 90\% interval-based equivalence checks. Overall accuracy changes by less than 3.3 percentage points per model, with intervals including zero. At the case level, 7--50\% of leading diagnoses switch, and 62--86\% of switches favor less prevalent alternatives (70\% pooled). For Qwen2.5-7B, 130 decisions change from incorrect to correct and 101 change from correct to incorrect, leaving a net gain of 29 despite 231 changes in correctness. The paired counts resolve the direction of individual changes that aggregate accuracy combines (Figure~\ref{fig:followup-context}). Because the referral prompt also suggests that common conditions have already been ruled out, these paired results quantify the effect of the full referral framing.

\subsection{Orphanet phenotype differentials and patient-age information}
\label{app:followup-orphanet}

\paragraph{Orphanet-based diagnostic differentials.}
We evaluate 599 vignettes with ten phenotypically similar candidate diagnoses, constructed from Orphanet phenotype-frequency and disease-prevalence metadata \citep{orphadata_phenotypes}. This experiment extends the annotation comparison in Section~\ref{app:followup-provenance} to newly constructed vignettes. Across nine usable models, the evidence coefficient correlates with accuracy within the Orphanet suite (Spearman $\rho=0.917$, permutation $p=0.0011$) and preserves the evidence-coefficient ordering from the original 82-disease benchmark ($\rho=0.883$, permutation $p=0.0023$). The prior coefficient correlates with excess prior-favoring errors ($\rho=0.850$, permutation $p=0.0060$). These findings extend the analysis to an independently curated disease--phenotype source with more closely related candidates. Because vignettes are generated using the same frequencies used to construct their evidence feature, that feature alone identifies the intended diagnosis in 590 of 599 cases (98.5\%). The shared phenotype representation provides a controlled test of ranking behavior among phenotypically related diagnoses.

\paragraph{Patient age as case-specific context.}
Subgroup-specific clinical evidence is relevant beyond age: a study of multiple myeloma biopsies reported sex-related differences in plasma-cell density and spatial organization \citep{raghavan2026myeloma}. We separately test 57 pairs of pediatric-onset and adult-onset diagnoses with weakly distinguishing findings. Each case is presented with child, adult, or unspecified patient age, allowing an age contrast while retaining the diagnostic alternatives. The age contrast shifts choices in several checkpoints with high output coverage: Qwen2.5-32B selects the pediatric diagnosis with probability 0.851 for a child, 0.193 for an adult, and 0.439 when age is unspecified. Qwen2.5-72B shows corresponding values of 0.877, 0.246, and 0.500. Table~\ref{tab:age-context} reports representative models and valid-output coverage. This experiment shows that models can condition diagnostic choices on patient age, a clinical variable not represented in the global prevalence feature. We report model-level probabilities alongside output coverage.

\begin{table}[t]
\centering
\small
\setlength{\tabcolsep}{5pt}
\caption{Age-dependent preference for the pediatric diagnosis in the 57-pair onset experiment. Probabilities use valid outputs; coverage is the fraction of successfully parsed responses, and $n$ is the valid comparison count reported by the analysis.}
\label{tab:age-context}
\begin{tabular}{lrrrrr}
\toprule
\textbf{Checkpoint} & \textbf{Child} & \textbf{Adult} & \textbf{Unspecified} & \textbf{Coverage} & $\boldsymbol{n}$ \\
\midrule
Qwen2.5-32B & 0.851 & 0.193 & 0.439 & 1.000 & 114 \\
Qwen2.5-72B & 0.877 & 0.246 & 0.500 & 1.000 & 114 \\
Phi-3.5-mini & 0.763 & 0.237 & 0.421 & 1.000 & 114 \\
Med42-8B & 0.816 & 0.263 & 0.500 & 1.000 & 114 \\
Phi-4 & 0.877 & 0.246 & -- & 0.433 & 65 \\
\bottomrule
\end{tabular}
\end{table}

\subsection{Equal-accuracy models with different differential rankings}
\label{app:followup-matched}

To examine variation in rankings at equal top-1 accuracy, we compare two Mistral-family checkpoints. Mistral-7B-Instruct and Nous-Hermes-2-7B each achieve 62.4\% top-1 accuracy on the 984-case primary benchmark, yet their fitted prior coefficients and top-3 accuracy differ (Table~\ref{tab:matched-models}). Mistral's prior coefficient exceeds Nous-Hermes-2's by 0.097 (95\% CI $[0.060,0.138]$), while its top-3 accuracy is 5.4 percentage points lower (95\% CI for Mistral minus Nous-Hermes-2: $[-9.2,-2.1]$ points). The evidence-coefficient contrast is smaller, $0.016$ (95\% CI $[-0.002,0.037]$). The intervals resample the 82 target diseases. The paired comparison reveals differences in the prevalence coefficient and in the composition of the top-three differential at identical top-1 accuracy.

\begin{table}[t]
\centering
\small
\setlength{\tabcolsep}{6pt}
\caption{Two models with equal top-1 accuracy but different fitted prior coefficients and top-3 accuracy. Comparisons use disease-clustered bootstrap intervals over 82 target diseases.}
\label{tab:matched-models}
\begin{tabular}{lrrrr}
\toprule
\textbf{Checkpoint} & \textbf{Top-1 (\%)} & $\boldsymbol{\gp}$ & $\boldsymbol{\gev}$ & \textbf{Top-3 (\%)} \\
\midrule
Mistral-7B-Instruct & 62.4 & 0.112 & 0.325 & 80.6 \\
Nous-Hermes-2-7B & 62.4 & 0.016 & 0.308 & 86.0 \\
\bottomrule
\end{tabular}
\end{table}

%% file: references.bib
@article{perets2025cupcase,
  title={{CUPCase}: Clinically Uncommon Patient Cases and Diagnoses Dataset},
  author={Perets, Oriel and Ben Shoham, Ofir and Grinberg, Nir and Rappoport, Nadav},
  journal={Proceedings of the AAAI Conference on Artificial Intelligence},
  volume={39},
  number={27},
  pages={28293--28301},
  year={2025},
  doi={10.1609/aaai.v39i27.35050}
}

@article{chen2026rarearena,
  title={{RareArena}: a comprehensive benchmark dataset unveiling the potential of large language models in rare disease diagnosis},
  author={Chen, Haichao and Zhao, Zhengyun and Zhou, Songchi and Hu, Shikai and Wang, Jinyuan and Jin, Ye and Jin, Xianghong and Tham, Yih Chung and Wang, Xiaofei and Ma, Weizhi and Wu, Honghan and Sheng, Bin and Zhang, Shuyang and Yu, Sheng and Wong, Tien Yin},
  journal={The Lancet Digital Health},
  volume={8},
  number={2},
  pages={100953},
  year={2026},
  doi={10.1016/j.landig.2025.100953}
}

@article{wu2025medcasereasoning,
  title={{MedCaseReasoning}: Evaluating and learning diagnostic reasoning from clinical case reports},
  author={Wu, Kevin and Wu, Eric and Thapa, Rahul and Wei, Kevin and Zhang, Angela and Suresh, Arvind and Tao, Jacqueline J. and Sun, Min Woo and Lozano, Alejandro and Zou, James},
  journal={arXiv preprint arXiv:2505.11733},
  year={2025}
}

@article{ma2024clibench,
  title={{CliBench}: A Multifaceted and Multigranular Evaluation of Large Language Models for Clinical Decision Making},
  author={Ma, Mingyu Derek and Ye, Chenchen and Yan, Yu and Wang, Xiaoxuan and Ping, Peipei and Chang, Timothy S. and Wang, Wei},
  journal={arXiv preprint arXiv:2406.09923},
  year={2024}
}

@article{jiang2025medagentbench,
  title={{MedAgentBench}: A Virtual {EHR} Environment to Benchmark Medical {LLM} Agents},
  author={Jiang, Yixing and Black, Kameron C. and Geng, Gloria and Park, Danny and Zou, James and Ng, Andrew Y. and Chen, Jonathan H.},
  journal={NEJM AI},
  volume={2}, number={9}, year={2025}, doi={10.1056/AIdbp2500144}
}

@inproceedings{zhu2026diagnosisarena,
  title={{DiagnosisArena}: Benchmarking diagnostic reasoning for large language models},
  author={Zhu, Yakun and Huang, Zhongzhen and Mu, Linjie and Huang, Yutong and Nie, Wei and Liu, Jiaji and Zhang, Shaoting and Liu, Pengfei and Zhang, Xiaofan},
  booktitle={Findings of the Association for Computational Linguistics},
  pages={3074--3098},
  year={2026},
  url={https://aclanthology.org/2026.findings-acl.151/}
}

@article{plackett1975analysis,
  title={The analysis of permutations},
  author={Plackett, Robin L.},
  journal={Journal of the Royal Statistical Society: Series C (Applied Statistics)},
  doi={10.2307/2346567},
  volume={24},
  number={2},
  pages={193--202},
  year={1975}
}

@book{luce1959individual,
  title={Individual Choice Behavior: A Theoretical Analysis},
  author={Luce, R. Duncan},
  publisher={Wiley},
  year={1959}
}

@incollection{mcfadden1974conditional,
  title={Conditional logit analysis of qualitative choice behavior},
  author={McFadden, Daniel},
  booktitle={Frontiers in Econometrics},
  editor={Zarembka, Paul},
  pages={105--142},
  publisher={Academic Press},
  year={1974}
}

@inproceedings{park2025geometry,
  title={The Geometry of Categorical and Hierarchical Concepts in Large Language Models},
  author={Park, Kiho and Choe, Yo Joong and Jiang, Yibo and Veitch, Victor},
  booktitle={International Conference on Learning Representations},
  year={2025}
}

@article{ness2025medfuzz,
  title={{MedFuzz}: Exploring the Robustness of Large Language Models in Medical Question Answering},
  author={Ness, Robert Osazuwa and Matton, Katie and Helm, Hayden and Zhang, Sheng and Bajwa, Junaid and Priebe, Carey E. and Horvitz, Eric},
  journal={arXiv preprint arXiv:2406.06573},
  year={2024},
  url={https://arxiv.org/abs/2406.06573}
}

@inproceedings{liu2025rmbench,
  title={{RM-Bench}: Benchmarking Reward Models of Language Models with Subtlety and Style},
  author={Liu, Yantao and Yao, Zijun and Min, Rui and Cao, Yixin and Hou, Lei and Li, Juanzi},
  booktitle={International Conference on Learning Representations},
  year={2025}
}

@article{gargano2024hpo,
 title={The Human Phenotype Ontology in 2024: phenotypes around the world},
 author={Gargano, Michael A. and Matentzoglu, Nicolas and Coleman, Ben and others},
 journal={Nucleic Acids Research}, volume={52}, number={D1}, pages={D1333--D1346},
 year={2024}, doi={10.1093/nar/gkad1005}
}

@article{turner2020pl,
 title={Modelling rankings in {R}: the {PlackettLuce} package},
 author={Turner, Heather L. and van Etten, Jacob and Firth, David and Kosmidis, Ioannis},
 journal={Computational Statistics}, volume={35}, number={3}, pages={1027--1057}, year={2020},doi={10.1007/s00180-020-00959-3}
}

@article{fisher2019reliance,
 title={All Models are Wrong, but Many are Useful: Learning a Variable's Importance by Studying an Entire Class of Prediction Models Simultaneously},
 author={Fisher, Aaron and Rudin, Cynthia and Dominici, Francesca},
 journal={Journal of Machine Learning Research}, volume={20}, number={177}, pages={1--81}, year={2019},url={https://jmlr.org/papers/v20/18-760.html}
}

@inproceedings{oakdenrayner2020hidden,
 title={Hidden Stratification Causes Clinically Meaningful Failures in Machine Learning for Medical Imaging},
 author={Oakden-Rayner, Luke and Dunnmon, Jared and Carneiro, Gustavo and Re, Christopher},
 booktitle={Proceedings of the ACM Conference on Health, Inference, and Learning}, year={2020},
 doi={10.1145/3368555.3384468}
}

@book{train2009choice,
 title={Discrete Choice Methods with Simulation}, author={Train, Kenneth E.},
 publisher={Cambridge University Press}, edition={2}, year={2009},
 url={https://eml.berkeley.edu/books/choice2.html}
}

@inproceedings{wang2024direct,
 title={DiReCT: Diagnostic Reasoning for Clinical Notes via Large Language Models},
 author={Wang, Bowen and Chang, Jiuyang and Qian, Yiming and Chen, Guoxin and Chen, Junhao and Jiang, Zhouqiang and Zhang, Jiahao and Nakashima, Yuta and Nagahara, Hajime},
 booktitle={Advances in Neural Information Processing Systems, Datasets and Benchmarks Track},year={2024},
 url={https://arxiv.org/abs/2408.01933}
}

@inproceedings{geifman2017selective,
 title={Selective Classification for Deep Neural Networks},
 author={Geifman, Yonatan and El-Yaniv, Ran},
 booktitle={Advances in Neural Information Processing Systems},year={2017},
 url={https://arxiv.org/abs/1705.08500}
}

@inproceedings{dettmers2023qlora,
  title={{QLoRA}: Efficient Finetuning of Quantized {LLMs}},
  author={Dettmers, Tim and Pagnoni, Artidoro and Holtzman, Ari and Zettlemoyer, Luke},
  booktitle={Advances in Neural Information Processing Systems},
  year={2023},
  url={https://arxiv.org/abs/2305.14314}
}

@inproceedings{wang2023selfconsistency,
  title={Self-Consistency Improves Chain of Thought Reasoning in Language Models},
  author={Wang, Xuezhi and Wei, Jason and Schuurmans, Dale and Le, Quoc V. and Chi, Ed H. and Narang, Sharan and Chowdhery, Aakanksha and Zhou, Denny},
  booktitle={International Conference on Learning Representations},
  year={2023},
  url={https://arxiv.org/abs/2203.11171}
}

@misc{johnson2023mimicdemo,
  title={{MIMIC-IV} Clinical Database Demo},
  author={Johnson, Alistair and Bulgarelli, Lucas and Pollard, Tom and Horng, Steven and Celi, Leo Anthony and Mark, Roger},
  howpublished={PhysioNet},
  year={2023},
  url={https://physionet.org/content/mimic-iv-demo/}
}

@inproceedings{wei2026medreamm,
  title={{MedReaMM}: Evaluating Large Multimodal Models on Expert-Level Clinical Diagnostic Synthesis},
  author={Wei, Lai and Chen, Yuchao and Cao, Zhenbiao and Zhang, Xiaojin and Wei, Zhongyu and Wang, Bangting and Chen, Wei and Bai, Xiang},
  booktitle={Findings of the Association for Computational Linguistics: EMNLP 2026},
  pages={18590--18618},
  year={2026},
  doi={10.18653/2026.findings-emnlp.881},
  url={https://aclanthology.org/2026.findings-emnlp.881/}
}

@misc{orphadata_phenotypes,
  author={{Orphadata}},
  title={Phenotypes},
  year={2026},
  note={Data resource, accessed November 2026},
  url={https://www.orphadata.com/_phenotypes/}
}

@inproceedings{raghavan2026deductive,
  author={Raghavan, Dharini},
  title={Deductive Constraint Satisfaction vs. Prevalence Priors: Benchmarking {LLM} Logic in Clinical Diagnostics},
  booktitle={ICLR 2026 Workshop on Logical Reasoning of Large Language Models},
  year={2026},
  url={https://openreview.net/pdf/c71e0854a01f7e09e29cd803fc5521fb8977050a.pdf}
}

@inproceedings{raghavan2026phora,
  author={Raghavan, Dharini and Madabhushi, Advait and Singh, Amritpal and Lebowitz, Mendel and Modanwal, Gourav and Madabhushi, Anant},
  title={{PHORA}: Physiology-Guided Hierarchical Ordinal Radiomics for {LI-RADS} Classification in Multiphase {CT}},
  booktitle={Medical Image Computing and Computer Assisted Intervention -- MICCAI 2026 Workshops and Challenges},
  year={2026},
  url={https://papers.miccai.org/miccai-2026-sat/AMPLIFAI_007.html}
}

@article{raghavan2026rollouts,
  author={Raghavan, Dharini and Singh, Amritpal},
  title={Do Better Imagined Rollouts Mean Better Robot Control? A Controlled Study of World-Model Evaluation Under Feedback},
  journal={arXiv preprint arXiv:2609.02811},
  year={2026},
  url={https://arxiv.org/abs/2609.02811}
}

@article{raghavan2026generationpath,
  author={Raghavan, Dharini and Singh, Amritpal and Madabhushi, Anant},
  title={Fairness Evaluation for Diffusion and Flow Models Should Account for the Generation Path: Implications for Clinical Imaging},
  journal={arXiv preprint arXiv:2611.28077},
  year={2026},
  url={https://arxiv.org/abs/2611.28077}
}

@article{raghavan2026avid,
  author={Raghavan, Dharini and Rao, Vishnu and {Sethu Selvi S}},
  title={{AVID}: A Weakly Aligned {RGB}-Infrared Dataset and Perturbation Benchmark for Tiny Aerial Targets},
  journal={arXiv preprint arXiv:2610.40949},
  year={2026},
  url={https://arxiv.org/abs/2610.40949}
}

@article{raghavan2026octacmd,
 author={Raghavan, Dharini and Kar, Sudeshna Sil and Shiromani, Sakshi and AlBadri, Ahmed and Jain, Nieraj and Mehta, Puja K. and Modanwal, Gourav and Madabhushi, Anant},
 title={Retinal {OCTA}-derived microvascular remodeling is associated with coronary microvascular dysfunction in women with ischemia and no obstructive coronary artery disease: A pilot study},
 journal={American Journal of Preventive Cardiology}, volume={29}, pages={101671}, year={2026}, doi={10.1016/j.ajpc.2026.101671}}

@article{raghavan2023ehg,
 author={Raghavan, Dharini and Adithya, H. H. and Raghuram, S. and Suma, K. V. and Kulhalli, Tricha},
 title={Analysis of electrohysterogram signals and prediction of preterm births using machine learning},
 journal={Biomedical Engineering: Applications, Basis and Communications}, volume={35}, number={6}, pages={2350029}, year={2023}, doi={10.4015/s1016237223500291}}

@inproceedings{suma2022mripet,
 author={Suma, K. V. and Raghavan, Dharini and Ganesh, Puneeth},
 title={Deep Learning for Alzheimer's Disease Detection using Multimodal {MRI-PET} Fusion},
 booktitle={2022 4th International Conference on Circuits, Control, Communication and Computing (I4C)}, pages={287--292}, year={2022}, doi={10.1109/I4C57141.2022.10057623}}

@article{suma2024lightcardiac,
 author={Suma, K. V. and Koppad, Deepali B. and Raghavan, Dharini and Manjunath, P. R.},
 title={{LightCardiacNet}: light-weight deep ensemble network with attention mechanism for cardiac sound classification},
 journal={Systems Science \& Control Engineering}, volume={12}, number={1}, pages={2420912}, year={2024}, doi={10.1080/21642583.2024.2420912}}

@article{raghavan2026retonco,
 author={Raghavan, Dharini and Singh, Amritpal and Modanwal, Gourav and Madabhushi, Anant},
 title={26-A-21608-ACC {RetOncoMACE}: An AI-informed cardio-oncology retinal signature for cardiovascular risk prediction in cancer patients},
 journal={Journal of the American College of Cardiology}, volume={87}, number={13 Supplement}, pages={A1123}, year={2026}, note={Conference abstract}, doi={10.1016/j.jacc.2026.02.2754}}

@inproceedings{raghavan2023setnet,
 author={Raghavan, Dharini and {Sethu Selvi S}},
 title={{SETNET}: A Sparse Ensemble Network for Drone Localization and Zero Shot Drone Tracking in Real Time Surveillance Videos},
 booktitle={2023 IEEE International Conference on Acoustics, Speech, and Signal Processing Workshops (ICASSPW)}, year={2023}, doi={10.1109/ICASSPW59220.2023.10193217}}

@article{raghavan2026acuity,
 author={Raghavan, Dharini and Singh, Amritpal and Kar, Sudeshna Sil and Chawla, Rohan and Madabhushi, Anant},
 title={Quality-Aware Deep Learning Improves Prediction of Best Corrected Visual Acuity from Retinal Fundus Images},
 journal={Investigative Ophthalmology \& Visual Science}, volume={67}, number={7}, pages={5685}, year={2026}, note={Conference abstract}}

@inproceedings{raghavan2023irsetnet,
 author={Raghavan, Dharini and {Sethu Selvi S} and Raghuram, S. and Rao, Vishnu R. and Srinidhi, A. V.},
 title={{IR-SETNET}: Sparsity Aware Ensemble Network for Infrared Imaging Based Drone Localization and Tracking in Distorted Surveillance Videos},
 booktitle={2023 IEEE International Conference on Image Processing Challenges and Workshops (ICIPCW)}, year={2023}, doi={10.1109/ICIPC59416.2023.10328384}}

@misc{raghavan2023glucose,
 author={Raghavan, Dharini and Suma, K. V. and Karki, Maya V. and Sharma, Narayana and Rao, Gundu},
 title={Non-Invasive Continuous Glucose Monitoring using Near Infrared Sensors and {PSO-ANN} Algorithm},
 howpublished={TechRxiv preprint}, year={2023}, doi={10.36227/techrxiv.24465955.v1}}

@inproceedings{raghavan2023antenna,
 author={Raghavan, Dharini and Sujatha, B. and {Chinmayi B S} and Rao, Bhavana B and Kiran, John},
 title={Ant Colony Optimization Based Support Vector Regression Algorithm for Performance Prediction of Wearable Textile Antennas},
 booktitle={2023 Global Conference on Information Technologies and Communications (GCITC)}, pages={1--8}, year={2023}, doi={10.1109/GCITC60406.2023.10425975}}

@article{raghavan2026myeloma,
 author={Raghavan, Dharini and Madabhushi, Advait and Singh, Amritpal and Pathak, Tilak and Corredor, German and Nooka, Ajay K. and Madabhushi, Anant},
 title={Sex-specific plasma-immune architectural differences in bone marrow predicts overall survival in multiple myeloma},
 journal={Cancer Research}, volume={86}, number={7 Supplement}, pages={5078}, year={2026}, note={Conference abstract}, url={https://aacrjournals.org/cancerres/article/86/7_Supplement/5078/779623}}

@article{raghavan2023elm,
 author={Raghavan, Dharini and Suma, K. V. and Ganesh, Puneeth N.},
 title={Assessment of neuroimaging data and identification of Alzheimer's disease using extreme learning machines},
 journal={Journal of Machine Learning for Modeling and Computing}, volume={4}, number={1}, pages={77--93}, year={2023}, doi={10.1615/JMachLearnModelComput.2023048413}}

@inproceedings{feng2026diagbench,
 author={Feng, Huawei and Shi, Dongsheng and Wang, Linlin},
 title={{DiagBench}: Evaluating Diagnostic Revision in Large Language Models with Longitudinal Inpatient Records},
 booktitle={Findings of the Association for Computational Linguistics: IJCNLP-AACL 2026},
 pages={3821--3832}, year={2026}, doi={10.18653/2026.findings-aacl.193},
 url={https://aclanthology.org/2026.findings-aacl.193/}
}

@article{chen2026clindiag,
 author={Chen, Xi and Zhou, Hanyu and Yi, Huahui and You, Mingke and Liu, Weizhi and Wang, Li and Qin, Ziyuan and Li, Hairui and Zhang, Xue and Guo, Yingman and Li, Songlin and Hu, Yunan and Xiong, Qianjiang and Li, Rongxiao and Fan, Lei and Lao, Qicheng and Fu, Weili and Li, Jian and Li, Kang},
 title={Grounding large language models in clinical diagnostics},
 journal={Nature Communications}, volume={17}, pages={4401}, year={2026}, doi={10.1038/s41467-026-70274-w}
}

@article{robinson2020lirical,
 author={Robinson, Peter N. and Ravanmehr, Vida and others},
 title={Interpretable Clinical Genomics with a Likelihood Ratio Paradigm},
 journal={American Journal of Human Genetics}, volume={107}, number={3}, pages={403--417}, year={2020}, doi={10.1016/j.ajhg.2020.06.021}
}
